\documentclass[10pt,twocolumn,letterpaper]{article}

\usepackage[pagenumbers]{cvpr} 

\usepackage{newtxtext}
\usepackage{amssymb}
\usepackage{amsmath,amssymb}
\usepackage{algorithm}
\usepackage{algpseudocode}

\usepackage{tabularx}
\usepackage{array}
\usepackage{booktabs}

\usepackage{caption}
\usepackage{float}

\algrenewcommand{\algorithmicrequire}{\textbf{Input:}}
\algrenewcommand{\algorithmicensure}{\textbf{Output:}}

\DeclareCaptionFont{ractcaption}{\fontsize{9}{10.5}\selectfont}

\DeclareCaptionLabelFormat{ractlabel}{#1\hspace{0.35em}#2}

\DeclareCaptionLabelSeparator{ractsep}{\hspace{0.5em}}

\definecolor{cvprblue}{rgb}{0.21,0.49,0.74}
\usepackage[pagebackref,breaklinks,colorlinks,allcolors=cvprblue]{hyperref}

\usepackage{xspace}
\usepackage{algorithm}
\usepackage{algpseudocode}
\usepackage{amsmath,amssymb}
\usepackage{xcolor}
\definecolor{revisionblue}{RGB}{0,90,180}

\def\confName{CVPR}
\def\confYear{2027}

\title{CueBridge-WAM: Learning to Follow Human Demonstrations from Robot-Derived Task Contexts}

\hypersetup{
  pdftitle={CueBridge-WAM: Learning to Follow Human Demonstrations from Robot-Derived Task Contexts},
  pdfauthor={Zeyu Guo, Cong Wan, Zhihui Cai, Jingzhou You, Songlin Dong, Zhiheng Ma, Xinyuan Chang, Tianle Shi, Lin Peng, Zeyang Zhao, Ming Yu, Jizhou Han, Qiang Wang, Chenfei Xu, Yihong Gong}
}
\newcommand{\aff}[1]{\textsuperscript{#1}}
\newcommand{\authsep}{\hspace{1.1em}}
\author{%
  \renewcommand{\arraystretch}{1.15}%
  Zeyu Guo\aff{1}\authsep
  Cong Wan\aff{1}\authsep
  Zhihui Cai\aff{2}\authsep
  Jingzhou You\aff{1}\authsep
  Songlin Dong\aff{3,\textdagger}\authsep
  Zhiheng Ma\aff{3,4}\\
  Xinyuan Chang\aff{4}\authsep
  Tianle Shi\aff{5}\authsep
  Lin Peng\aff{1}\authsep
  Zeyang Zhao\aff{1}\authsep
  Ming Yu\aff{1}\\
  Jizhou Han\aff{1}\authsep
  Qiang Wang\aff{1}\authsep
  Chenfei Xu\aff{1}\authsep
  Yihong Gong\aff{1}\\[0.9em]
    $^{1}$Xi'an Jiaotong University \quad
  $^{2}$Southern University of Science and Technology \\
  $^{3}$Shenzhen University of Advanced Technology \quad
  $^{4}$Primotion \quad
  $^{5}$Shenzhen University\\[0.3em]
  {\small
    \aff{\textdagger}Corresponding author}\\[0.75em]
}

\begin{document}
\newcommand{\method}{\textsc{CueBridge-WAM}\xspace}
\newcommand{\contextdata}{RoboCue}

\maketitle
\begin{abstract}
This paper investigates whether diverse task contexts derived from robot executions can support human-demonstration-conditioned control without additional human--robot paired supervision. To this end, we introduce \method{}, a world--action model trained on six robot-derived context types. A reusable pipeline builds \contextdata{} from existing robot executions, offering potentially lower-cost context supervision. The model encodes these contexts into a shared task-context memory that conditions both video prediction and action generation. We further propose Response-Anchored Context Transfer (RACT) to coordinate learning by evaluating source-guided virtual updates under another context type while anchoring context-masked action responses. On RoboTwin, human-video conditioning achieves $56.0\%$ success on tasks held out from post-training and $90.0\%$ on seen tasks, without inference-time parameter updates. Aggregated across evaluated context types, unseen-task success reaches $58.3\%$, compared with $42.3\%$ for language-conditioned OpenWAM-Alpha. Ablations support the effectiveness of RACT. Further analysis shows that replacing default task instructions with image-based contexts, while retaining robot-demonstration supervision, improves human-demonstration transfer.
Paired real-robot trials show lower goal-pair inconsistency and a modest increase in rollout success with anchoring.
\end{abstract}

\section{Introduction}
\label{sec:intro}
Learning new tasks from demonstrations is an important goal
for general-purpose robotics. Recent vision--language--action
models (VLAs)~\cite{zitkovich2023rt2,kim2025openvla,black2025pi0}
and world--action models
(WAMs)~\cite{ye2026dreamzero,wang2026openwam}
have advanced robot manipulation.
Rather than collecting robot demonstrations and fine-tuning
for every new task, robotic in-context learning (ICL) specifies
tasks through inference-time context without task-specific
parameter updates~\cite{zhou2026zerowam,chen2026host}.
Such \emph{task context} can include object annotations,
goal images, trajectory sketches, tutorials, and demonstration
videos that convey task-relevant objects, spatial relations,
and execution steps~\cite{jiang2023vima,gu2024rttrajectory,fan2025interleavevla}.
Supporting multiple input formats, however, does not by itself
establish that learned task-conditioning capabilities transfer
beyond the context sources covered by paired training.
We therefore study how a robot can learn from diverse task
contexts and reuse this capability under a held-out context
source, including when executing tasks held out from
post-training. 

\begin{figure*}[t]
    \centering
    \includegraphics[width=\textwidth]{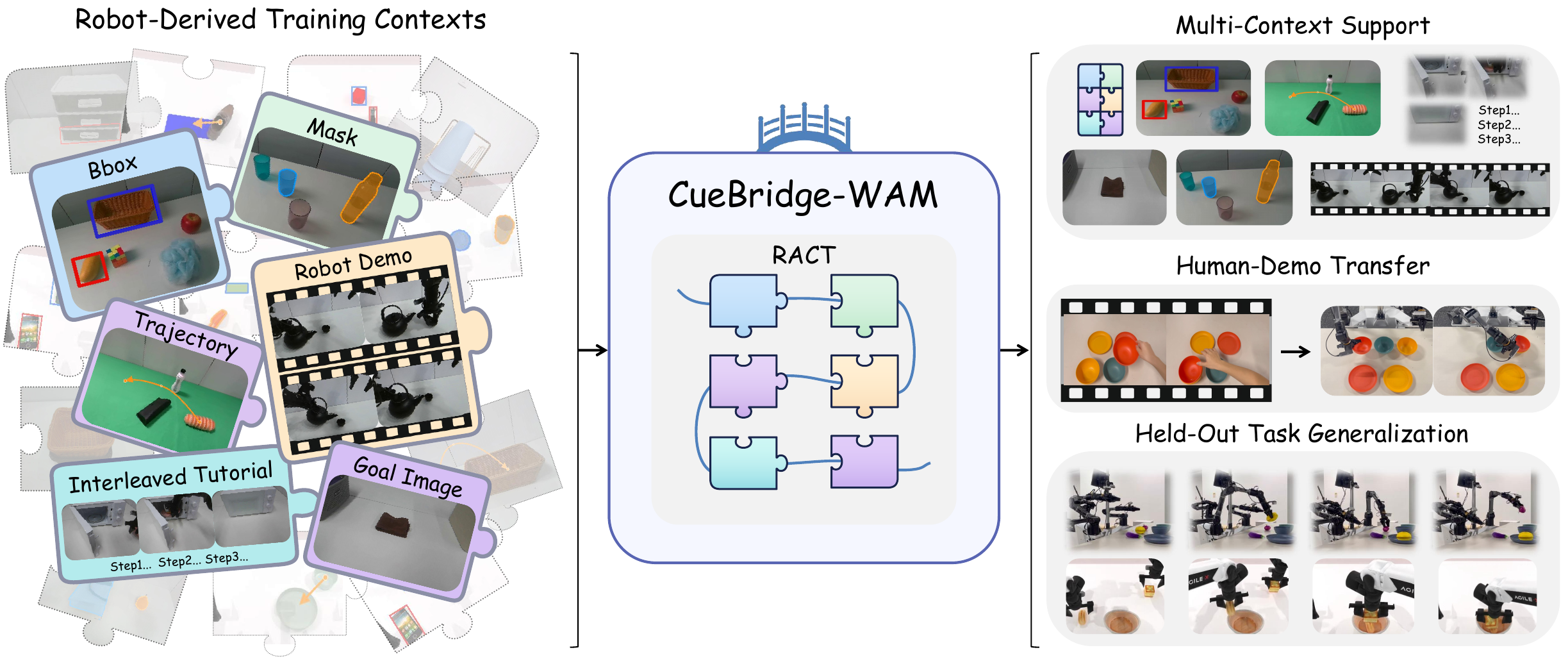}
\caption{\textbf{Multi-context support and generalization.} Scattered puzzle pieces represent heterogeneous robot-derived task contexts. 
Within \method{}, the unifying thread is a visual metaphor for RACT's role in promoting cross-context learning, where updates learned from one context type can benefit another.
The policy supports multiple context formats, follows human demonstrations without additional human--robot paired training, and generalizes to held-out task configurations.}
    \label{fig:overview}
\end{figure*}

Recent studies have explored human-video conditioning
through paired supervision.
Zero-WAM constructs semantically matched human videos from robot trajectories and introduces in-context future prediction to improve demonstration use~\cite{zhou2026zerowam}. HOST learns a progress-aligned predictive cascade, first from robot--robot pairs and then through human--robot paired adaptation~\cite{chen2026host}. 
These approaches learn human-demonstration conditioning through corresponding human--robot pairs, whose construction requires additional demonstration collection or generation and reliable semantic matching.
In contrast, diverse task contexts can be constructed by reusing existing robot observations, actions, and metadata, potentially lowering supervision costs by avoiding additional human-demonstration collection or generation for pairing. 
This raises a complementary question: \emph{can learning from these robot-derived contexts support human-demonstration conditioning without additional human–robot context pairing?}


Our central hypothesis is that learning from complementary robot-derived task expressions can improve task conditioning when the demonstration source changes from robots to humans. 
Object annotations, goal states, motion sketches, and demonstrations emphasize different aspects of a task while sharing information about what should be manipulated and what outcome should be achieved. We investigate whether learning across these forms supports human-demonstration-conditioned execution on both seen tasks and tasks held out from post-training. 

To study this hypothesis, we introduce \method{}, a context-conditioned world--action model built on OpenWAM-Alpha~\cite{wang2026openwam}. A shared task-context memory allows diverse contexts to condition both video prediction and action generation.
To expand diverse supervision with reduced additional data-construction effort, we develop a reusable context-construction pipeline based on existing robot executions. 
It extracts task information from recorded observations, actions, and metadata to construct six context types paired with robot executions, avoiding the additional collection or generation of human demonstrations for task pairing. The same construction and validation workflow can be applied to additional suitable episodes to expand data volume and task coverage. We use it to build \textbf{\contextdata{}} from subsets of RoboCOIN and RoboMIND~\cite{wu2026robocoin,wu2025robomind,hou2026robomind2}, and to construct context--execution pairs for RoboTwin~\cite{chen2025robotwin2} and self-collected Cobot Magic demonstrations.

Diverse contexts share conditioning parameters, so learning under one context type can affect performance under others. Simply mixing their supervised losses does not explicitly assess these learning interactions. We therefore propose \emph{Response-Anchored Context Transfer} (RACT) to encourage learning updates that benefit different context types. RACT constructs a virtual update under one context type and evaluates it through the action loss under another. 
However, cross-context gains may reflect better general execution without improved responsiveness to context-specified goals. Masked-response anchoring therefore limits changes in action predictions under matched context-masked inputs during the virtual update, introducing a local preference for context-dependent improvements.

We first train on \contextdata{} and then post-train separately on RoboTwin and self-collected Cobot Magic data for simulation and real-world evaluation, respectively. Human demonstrations are excluded from our additional context--execution supervision, and no parameter update occurs at inference.

On RoboTwin, human-video conditioning achieves $90.0\%$ success on seen tasks and $56.0\%$ on tasks held out from post-training. The former evaluates transfer to a held-out context source, while the latter additionally tests execution on held-out tasks. Across context types, unseen-task success improves from $42.3\%$ to $58.3\%$ relative to OpenWAM-Alpha, and seen-task success increases from $73.3\%$ to $76.7\%$. Moreover, ablation and analysis studies support the value of diverse context supervision and RACT, while real-robot evaluations 
provide evidence of improved goal-conditioned execution.


Our contributions are threefold. 
\textbf{First}, multi-context modeling and generalization. We introduce \method{}, which supports diverse robot-derived task contexts, generalizes to human demonstrations excluded from additional paired training, and achieves strong performance on unseen tasks by following task contexts.
\textbf{Second}, a reusable context-construction pipeline. We construct \contextdata{}, a dataset covering six task-context types, and apply the same workflow to additional robot executions, providing a practical route to scaling context supervision and task coverage.
\textbf{Third}, coordinated cross-context learning through RACT. By evaluating source-guided updates under another context and anchoring masked responses, RACT encourages compatible, context-dependent learning across task interfaces.


\section{Related Work}
\label{sec:related}

\noindent\textbf{World--action models.}
VLAs such as RT-2~\cite{zitkovich2023rt2},
OpenVLA~\cite{kim2025openvla}, and $\pi_0$~\cite{black2025pi0}
connect vision--language representations with robot actions.
VideoVLA~\cite{shen2025videovla}, DreamZero~\cite{ye2026dreamzero},
and LingBot-VA~\cite{li2026lingbotva} combine visual prediction
with action generation. OpenWAM~\cite{wang2026openwam}
systematically studies this coupling and its scaling.
We build on OpenWAM-Alpha to study transferable conditioning
across diverse task-context sources.

\vspace{4pt}
\noindent\textbf{Multimodal task specification.}
BC-Z~\cite{jang2022bcz} conditions policies on language or human
videos. VIMA~\cite{jiang2023vima} and
Interleave-VLA~\cite{fan2025interleavevla} support interleaved
visual--textual task specifications, with the latter constructing
supervision from existing robot data.
RT-Trajectory~\cite{gu2024rttrajectory} and
PixelVLA~\cite{liang2026pixelvla} use trajectory sketches and
pixel-level prompts, respectively.
TraceVLA~\cite{zheng2025tracevla} instead supplies visual motion
history rather than desired task trajectories.
We combine complementary robot-derived task contexts to study
transfer beyond the context sources included in paired training.

\vspace{4pt}
\noindent\textbf{In-context learning and human demonstrations.}
GPT-3~\cite{brown2020language} and
Flamingo~\cite{alayrac2022flamingo} demonstrate language and
multimodal in-context learning. ICRT~\cite{fu2024icrt} and
Instant Policy~\cite{vosylius2025instant} condition robot actions
on demonstrations, while RoboTTT~\cite{jiang2026robottt}
scales visuomotor context through inference-time fast-weight updates.
Vid2Robot~\cite{jain2024vid2robot} and
Human2Robot~\cite{xie2025human2robot} learn video-conditioned
control from paired supervision.
Zero-WAM~\cite{zhou2026zerowam} constructs generated human--robot
pairs, while HOST~\cite{chen2026host} combines robot--robot
pretraining with human--robot adaptation.
SeeTraceAct~\cite{son2026seetraceact} improves spatial grounding
through visibility-aware future-trace prediction.
The Imitator Game~\cite{zhou2026imitatorgame} introduces
IG-10K paired human--robot data and a graded benchmark
distinguishing trajectory imitation from intent-level transfer.
Alternative routes include DemoDiffusion~\cite{park2026demodiffusion},
which refines retargeted human motion using a pretrained
diffusion policy, and WATCH~\cite{park2026watch}, which
pretrains WAMs through cross-video prediction on human--human pairs.
We study how diverse robot-derived context
supervision and cross-context optimization support transferable task conditioning. Human demonstrations serve as a held-out
source in the additional paired training, allowing evaluation
of source transfer alongside task generalization without
inference-time parameter updates.
\section{Method}
\label{sec:method}

\begin{figure*}[t]
\centering
\includegraphics[width=\textwidth]{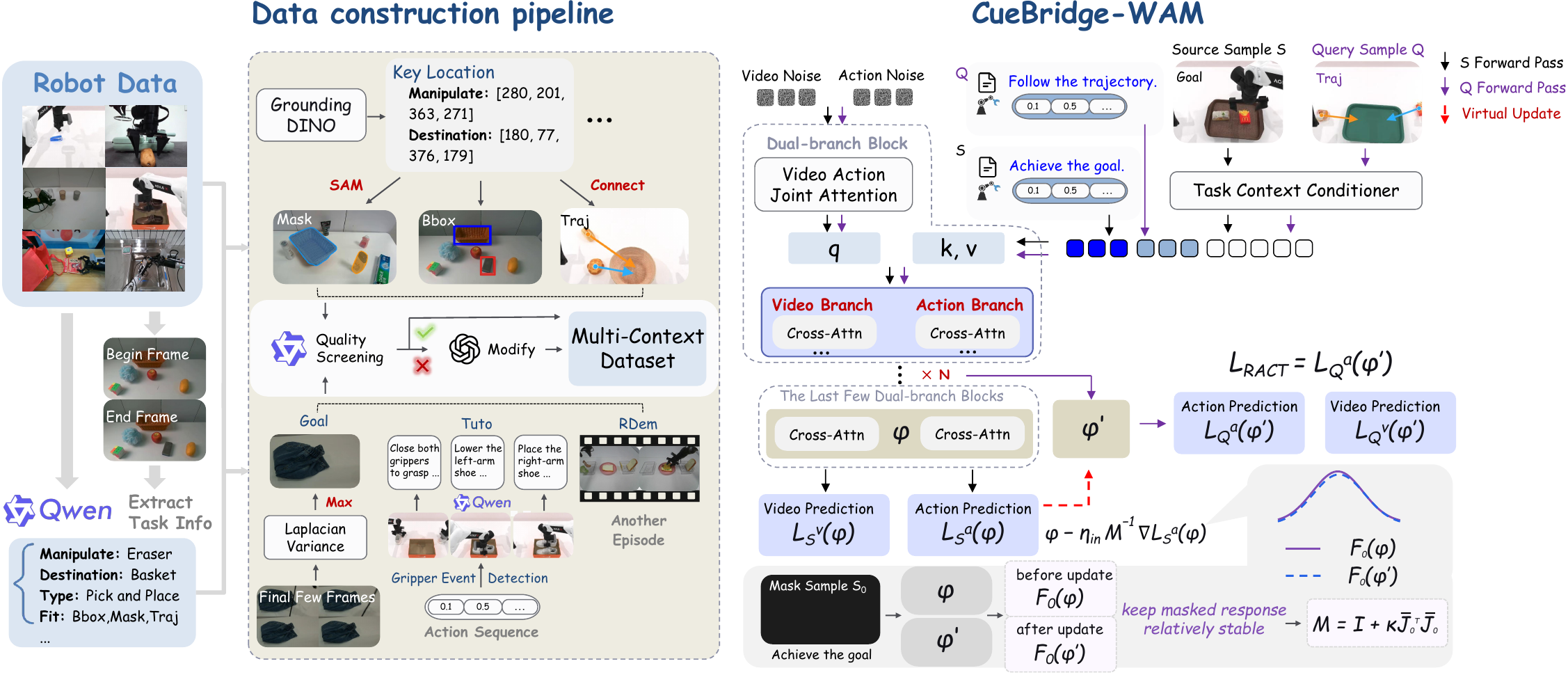}
\caption{\textbf{Context construction and RACT training.} \textbf{Left:} a reusable pipeline constructs six types of context--execution pairs from existing robot episodes.
\textbf{Right:} the \method{} architecture conditions video and action prediction through shared task-context memory. RACT evaluates source-guided virtual updates under another context type while anchoring masked responses. Black/purple arrows denote source/query passes, and red dashed arrows denote virtual updates.
}
\label{fig:pipeline}
\end{figure*}


At execution time $t$, the policy receives current visual observations $o_t$, proprioception $s_t$, a language prompt $\ell$, and a task context $c$. The prompt provides a general instruction but does not fully specify the task on its own. For example, ``Perform the task shown in the demonstration'' requires the policy to interpret the accompanying context to determine the intended goal and execution procedure.

During training, each robot episode $\tau$ provides future visual observations and action sequences for supervision. We construct samples $(o_t,s_t,\ell,c,\tau)$ using six types of task context: bounding boxes (Bbox), segmentation masks (Mask), goal images (Goal), trajectory sketches (Traj), interleaved image--text tutorials (Tuto), and robot demonstration videos (RDem).
The first five types form the image-based context (IBC) family, while robot demonstrations provide video-based contexts.
Human demonstration videos (HDem) are held out from our additional context-paired training and used only for evaluation.


\subsection{Robot-Derived Task Context Construction}
\label{sec:pipeline}



Existing robot datasets often lack annotations for diverse visual task contexts.
We develop a relatively low-cost, reusable pipeline that constructs six types of \textbf{context--execution pairs} from existing robot episodes (Fig.~\ref{fig:pipeline}, left). 

\vspace{4pt}
\noindent\textbf{Context suitability screening.}
Before construction, we use a VLM (Qwen3.8-Max~\cite{qwen2026qwen38max}) to assess task suitability for each context type based on the task instruction, optionally supplemented with the episode's initial and final frames. For example, trajectory sketches are favored for tasks involving clear object displacement, such as pick-and-place, whereas goal images are unsuitable when visually similar initial and final states fail to reveal task completion. Only suitable task--context combinations proceed to construction.

\noindent\textbf{Bounding boxes, masks, and trajectory sketches.}
Task metadata or a VLM (Qwen3.8-Max) identifies relevant object roles.
Grounding DINO~\cite{liu2024groundingdino} then localizes the relevant objects in the observations.
For bounding-box contexts, we draw role-colored boxes on the initial observation.
For mask contexts, we apply SAM~\cite{kirillov2023segment} to the localized objects and overlay role-colored segmentation masks.
For trajectory sketches, we localize the moving objects in selected frames of the query episode using Grounding DINO. We connect their image-plane centers and overlay the resulting displacement sketches on the initial observation.

\noindent\textbf{Goal images.}
We select a goal image from the final few frames of the query episode by maximizing Laplacian variance as a sharpness criterion~\cite{pertuz2013analysis}. 


\noindent\textbf{Interleaved tutorials.}
We construct tutorials by interleaving ordered keyframes and step
descriptions from a separate support episode of the same task.
Existing subtask annotations provide step boundaries and captions.
When such annotations are unavailable, we identify keyframes by analyzing the action sequences, particularly gripper opening and closing events, and use a VLM (Qwen3.8-Max) to generate descriptions grounded in the selected frames.

\noindent\textbf{Robot demonstrations.}
We use the original video of another episode as the demonstration context. For both tutorials and videos, 
support episodes are matched to queries by object roles. 
Support and query episodes are distinct.

\noindent\textbf{Quality control.}
We first use Qwen3.8-Max to assess whether the task context and its accompanying prompt jointly convey the intended task. Samples that fail this quality check are refined using GPT-6.1 Sol~\cite{openai2026gpt61sol}.

Applying this pipeline to the selected RoboCOIN and RoboMIND episodes yields \contextdata{}, our first-stage training dataset covering all six context types. The context annotations are paired with the original robot executions. 
We apply the same pipeline to RoboTwin and self-collected Cobot Magic executions.


\subsection{Context-Conditioned World--Action Modeling}
\label{sec:model}
\label{sec:architecture}
\label{sec:meta}
\label{sec:mask}

\vspace{4pt}
\noindent\textbf{Shared memory and dual-branch conditioning.}
Building on OpenWAM-Alpha~\cite{wang2026openwam}, we use a
shared \emph{Task Context Conditioner} to encode diverse
task contexts into memory for video prediction and action
generation (Fig.~\ref{fig:pipeline}, right).
Each context is represented as an ordered sequence of
visual or textual segments. Visual segments use the existing
Wan VAE~\cite{wan2025wan}, while textual segments use
UMT5~\cite{chung2023unimax}, followed by their corresponding
projections. These encoding routes are shared across context
types. We add role, type, and segment embeddings, together
with fixed 3D positional encodings for visual tokens, and
concatenate the resulting features into the task-context
memory $M_{\rm task}$.

This memory augments the existing language and proprioception
conditions $C^v$ and $C^a$ of the video and action branches:
\begin{equation}
\begin{aligned}
 \widetilde C^v
 &=\operatorname{Concat}_{\rm token}(C^v,M_{\rm task}),\\
 \widetilde C^a
 &=\operatorname{Concat}_{\rm token}(C^a,P_a(M_{\rm task})),
\end{aligned}
\label{eq:dual}
\end{equation}
where $P_a$ is a linear projection to the action-branch dimension,
shared across context types and layers. Both branches read the
augmented memories through their existing cross-attention layers.
Task tokens remain outside the joint video--action self-attention
sequence, preserving the original backbone structure. 
At inference, human demonstrations use the same visual encoding route and demonstration-type embedding as robot videos, with fixed model parameters.

\vspace{4pt}
\noindent\textbf{Response-anchored context transfer.}
We retain the inherited video and action objectives,
\begin{equation}
 L_{\rm base}=\lambda_v L^v+\lambda_a L^a,
\label{eq:base}
\end{equation}
and introduce \emph{Response-Anchored Context Transfer} (RACT)
to encourage transferable task-context use (Fig.~\ref{fig:pipeline}, right).

\noindent\textbf{(i) Cross-context update transfer.}
Mixed supervision optimizes predictions under different context types, but does not explicitly encourage learning from one type to benefit another. We introduce a source--query training step that evaluates the transfer of learning updates across context types.
This source--query split operates on training examples and is distinct from the support--query episode pairing used for context construction.

Write $\theta=(\phi,\psi)$, where $\phi$ contains LoRA
parameters~\cite{hu2022lora} in selected video and action
cross-attention projections. These parameters read the conditioning
memories and are shared across context types, with separate
weights for different layers and branches. The remaining
parameters $\psi$ retain their ordinary SFT trainability but are
fixed within the transfer computation as
$\bar\psi=\operatorname{sg}(\psi)$.

We sample source $S$ and query $Q$ from the same training task
pool with different context types. Each retains its own action
supervision; the two need not share an execution episode or
action labels. Using the full source context, we compute
\begin{equation}
\begin{aligned}
 g_S=\nabla_\phi L_S^a(\bar\psi,\phi),\quad
 \phi'_{\rm plain}=\phi-\eta_{\rm in}g_S.
\end{aligned}
\label{eq:source}
\end{equation}
The query loss $L_Q^a(\bar\psi,\phi'_{\rm plain})$ evaluates the model after this virtual source update. Backpropagating through the update encourages learning steps that are useful under another context type, rather than merely optimizing independent per-type losses. Both source and query losses in this computation use action supervision while retaining the full video--action computation.

\begin{table*}[!t]
\centering
\caption{\textbf{Main RoboTwin results.} Success rates (\%) on unseen and seen tasks. Bbox, Mask, Goal, Traj, and Tuto denote image-based contexts; RDem and HDem denote robot and human demonstrations. Zero-WAM unseen-task results are from~\cite{zhou2026zerowam}, while its seen-task results are from our evaluation.
OpenWAM-Alpha and \method{} aggregates pool trials, whereas Zero-WAM aggregates average task scores. Bold indicates the best-performing model in each row, comparing reference models with the Overall result of \method{}.}
\label{tab:main}
\label{tab:unseen}
\label{tab:seen}
\begingroup
\footnotesize
\setlength{\tabcolsep}{1.5pt}
\renewcommand{\arraystretch}{1.12}
\begin{tabular*}{\textwidth}
{@{\extracolsep{\fill}}l*{10}{c}@{}}
\toprule
 & \multicolumn{2}{c}{Reference models}
 & \multicolumn{8}{c}{\method{}} \\
\cmidrule(lr){2-3}\cmidrule(lr){4-11}
Task & OpenWAM-Alpha & Zero-WAM
 & Bbox & Mask & Goal & Traj & Tuto & RDem & HDem & Overall \\
\midrule
\multicolumn{11}{@{}l}{
\textit{Unseen tasks: held out from RoboTwin post-training}} \\
Place Object Scale & 8.3 & 24.7
 & 50.0 & 12.5 & 75.0 & 37.5 & 37.5
 & 20.0 & 30.0 & \textbf{36.7} \\
Stamp Seal & 45.0 & 47.0
 & 87.5 & 75.0 & 50.0 & 87.5 & 62.5
 & 90.0 & 100.0 & \textbf{80.0} \\
Move Stapler Pad & \textbf{76.7} & 69.1
 & 75.0 & 87.5 & 87.5 & 100.0 & 75.0
 & 80.0 & 40.0 & \textbf{76.7} \\
Place Bread Basket & 76.7 & 35.0
 & 75.0 & 75.0 & 75.0 & 62.5 & 100.0
 & 90.0 & 100.0 & \textbf{83.3} \\
Place Empty Cup & 5.0 & \textbf{84.9}
 & 25.0 & 25.0 & 12.5 & 12.5 & 12.5
 & 10.0 & 10.0 & 15.0 \\
\midrule
Overall (unseen)
 & 42.3 & 52.1
 & 62.5 & 55.0 & 60.0 & 60.0
 & 57.5 & 58.0 & 56.0 & \textbf{58.3} \\
\midrule
\multicolumn{11}{@{}l}{
\textit{Seen tasks: included in RoboTwin post-training}} \\
Handover Block & 63.3 & 10.0
 & 50.0 & 75.0 & 75.0 & 87.5 & 62.5
 & 60.0 & 90.0 & \textbf{71.7} \\
Move Pillbottle Pad & 86.7 & 28.3
 & 87.5 & 87.5 & 87.5 & 87.5 & 87.5
 & 90.0 & 100.0 & \textbf{90.0} \\
Place Mouse Pad & \textbf{70.0} & 20.0
 & 75.0 & 37.5 & 87.5 & 75.0 & 75.0
 & 50.0 & 80.0 & 68.3 \\
\midrule
Overall (seen)
 & 73.3 & 19.4
 & 70.8 & 66.7 & 83.3 & 83.3
 & 75.0 & 66.7 & 90.0 & \textbf{76.7} \\
\midrule
Overall (all)
 & 54.0 & 39.9
 & 65.6 & 59.4 & 68.8 & 68.8
 & 64.1 & 61.3 & 68.8 & \textbf{65.2} \\
\bottomrule
\end{tabular*}
\endgroup
\end{table*}

\noindent\textbf{(ii) Masked-response anchoring.}
Cross-context transfer alone does not reveal whether the model
has learned to use task context more effectively. For example, a more accurate grasp predictor may benefit both goal-image and video-conditioned tasks without improving identification
of the object or destination specified by either context.
We therefore seek updates that improve context-dependent
prediction, rather than relying solely on improvements in
general execution.

To introduce this preference, we construct a matched reference $S_0$ by masking the task context
in the shared memory for both the video and action branches.
Observations, proprioception, the outer prompt, and
structural markers remain unchanged, and matched forward passes
reuse the same noise, timesteps, and augmentations. This removes
the information supplied by the task context while preserving
the remaining execution conditions.

The model's response to $S_0$ before the virtual update serves
as an \emph{anchor}. We encourage the update to improve prediction
with the full source context while keeping this masked response
relatively stable. Directions that broadly change action
prediction can affect the masked response even without the
specific task context; in contrast, directions whose effects
depend on reading that task context may have a smaller impact on
the reference. Anchoring therefore biases the virtual step
toward context-dependent improvements. Since the masked input
may no longer identify the intended task, we do not impose
correct-action supervision on it or require its output to match
the full-context prediction.

Let $F_0(\phi)$ denote the vector of valid action-head predictions
on $S_0$, normalized by $\sqrt{m}$, where $m$ is the number of
valid elements. Its Jacobian
$J_0=\partial F_0/\partial\phi$ gives the local response change
$J_0\Delta$ induced by a small parameter update $\Delta$.
Using the source gradient $g_S$ from Eq.~\eqref{eq:source},
we define the anchored update through
\begin{equation}
\begin{split}
 \Delta^*=\arg\min_\Delta\bigg[
 g_S^\top\Delta
 +\frac{\|\Delta\|^2}{2\eta_{\rm in}}
 +\frac{\kappa}{2\eta_{\rm in}}\|J_0\Delta\|^2
 \bigg],
\end{split}
\label{eq:quadratic}
\end{equation}
where $\eta_{\rm in}>0$ is the virtual step size and
$\kappa\ge0$ controls anchoring strength. The three terms favor
full-context source-loss descent, control update magnitude,
and penalize changes to the masked response, respectively.
Solving this local quadratic problem yields the anchored
virtual update
\begin{equation}
 \phi'=\phi+\Delta^*=\phi-\eta_{\rm in}M^{-1}g_S,
\label{eq:constrained}
\end{equation}
where $M=I+\kappa\bar J_0^\top\bar J_0$ and
$\bar J_0=\operatorname{sg}(J_0)$.
The inverse metric attenuates source-gradient components that
strongly perturb the masked response, introducing a local
preference for context-dependent improvements.
During post-training, we recompute $M$ at every optimization step and hold it fixed during differentiation through the virtual update, while retaining gradients through $g_S$. The derivation and implementation details are provided
in the supplementary material.

\begin{algorithm}[t]

\captionsetup{
    font=ractcaption,
    labelfont=bf,
    textfont=normalfont,
    labelformat=ractlabel,
    labelsep=ractsep,
    justification=raggedright,
    singlelinecheck=false,
    format=plain,
    margin=0pt
}

\caption{Response-Anchored Context Transfer (RACT)}
\label{alg:context-training}

\fontsize{9}{11}\selectfont

\begin{algorithmic}[1]

\setlength{\itemsep}{0pt}
\setlength{\parsep}{0pt}

\Require Robot-context data; parameters $(\phi,\psi)$;
weights $\lambda_v,\lambda_a,\beta$;
virtual step size $\eta_{\rm in}>0$;
anchoring strength $\kappa\ge0$.
\Ensure Optimized parameters $(\phi,\psi)$.

\For{each post-training step}
    \State Sample a multi-context batch $\mathcal B$.
    \State Select $S,Q\subseteq\mathcal B$
        with different context types.
    \State Fix per-example randomness for repeated passes.
    \State $L_{\rm base}\gets
        \lambda_vL^v(\mathcal B)+\lambda_aL^a(\mathcal B)$
    \State $\bar\psi\gets\operatorname{sg}(\psi)$
    \State $g_S\gets\nabla_\phi L_S^a(\bar\psi,\phi)$;
        retain its derivative.
    \State Form $S_0$ by masking the task context
        in both branches.
    \State $\bar J_0\gets
        \operatorname{sg}(\partial F_0/\partial\phi)$
    \State Define the fixed operator
        $M\gets I+\kappa\bar J_0^\top\bar J_0$.
    \State Solve $Md=g_S$,
        preserving gradients through $g_S$.
    \State $\phi'\gets\phi-\eta_{\rm in}d$
        \Comment{virtual update}
    \State $L_{\rm RACT}\gets L_Q^a(\bar\psi,\phi')$
    \State $L_{\rm train}\gets L_{\rm base}+\beta L_{\rm RACT}$
    \State Update real parameters once using $L_{\rm train}$.
\EndFor


\end{algorithmic}
\end{algorithm}

We define the RACT loss by evaluating the anchored virtual
update on the query with its full task context. This loss is
combined with the base objective at every post-training step:
\begin{equation}
 L_{\rm RACT}=L_Q^a(\bar\psi,\phi'), \quad
 L_{\rm train}=L_{\rm base}+\beta L_{\rm RACT},
\label{eq:total}
\end{equation}
where $\beta$ weights $L_{\rm RACT}$.
Source and query examples also participate in $L_{\rm base}$.
Together, source supervision provides the learning direction, masked-response anchoring shapes the virtual update, and query supervision evaluates its usefulness under another context type. 
Anchoring shapes the virtual source update, while the base objective continues to train video and action prediction.
Only $\phi$ receives additional gradients from $L_{\rm RACT}$; $\psi$ receives ordinary SFT gradients. 
Algorithm~\ref{alg:context-training} summarizes training.

\section{Experiments}
\label{sec:experiments}
We evaluate task generalization and human-demonstration transfer on
RoboTwin, analyze the contributions of image-based contexts
(IBCs), RACT, and training-data scale, and further validate the effectiveness of our model in real-world robotic experiments.

\subsection{Experimental Setup}
\label{sec:exp-setup}

\noindent\textbf{Simulation setup.}
We evaluate on five unseen tasks and three seen tasks selected from RoboTwin~\cite{chen2025robotwin2}, using the AgileX ALOHA platform in the clean setting.
To ensure a fair comparison with Zero-WAM~\cite{zhou2026zerowam}, we followed their training task split and conducted post-training on the same 43 tasks, excluding all selected unseen tasks. We also adopt its revised success criteria for \texttt{stamp\_seal} and \texttt{move\_stapler\_pad} across all locally evaluated models.
We compare against OpenWAM-Alpha and Zero-WAM, trained and evaluated with text instructions and human demonstrations, respectively.
In contrast, our model is trained on diverse contexts excluding human demonstrations and evaluated on all context types, including human demonstrations.
The evaluated tasks and results are summarized in Table~\ref{tab:main}. We evaluate \method{} on 60 rollouts per task, with eight per IBC type and ten per demonstration type. Human evaluation demonstrations are generated demonstrations from HumanGen~\cite{zhou2026zerowam}.
In both simulation and real-world evaluations, task contexts are prepared before rollout and remain fixed throughout execution.

\noindent\textbf{Real-world setup.}
We evaluate on AgileX Cobot Magic using 120 self-collected episodes for post-training and 18 held-out episodes. The evaluation episodes use manipulated-object--target-object combinations absent from this training set, including cases with previously unseen objects. Each episode is evaluated separately under seven context types, including manually recorded human demonstrations. We compare \method{} with and without masked-response anchoring, alongside text-conditioned OpenWAM-Alpha as the baseline.
\noindent\textbf{Training setup.}
Starting from OpenWAM-Alpha, we train on \contextdata{} and then post-train separately on simulation or real-robot data. The three datasets contain 1,784, 2,150, and 720 context--execution pairs, respectively, corresponding to 10.26, 4.27, and 7.40 hours. Training uses six robot-derived context types, excluding human-demonstration pairs. RACT is applied at every post-training step. Training schedules, optimization settings, trainable modules, and input configurations are detailed in the supplementary material.

\subsection{Main Results}
\label{sec:main-results}

We evaluate generalization along two axes: the source of task
context and task membership in post-training.
Human demonstrations are held out from additional paired
supervision, while the selected unseen tasks are excluded
from post-training. Their combination tests human-conditioned
execution under both forms of holdout.

\noindent\textbf{Transfer to human demonstrations.}
With human-video context, \method{} achieves $56.0\%$ success
on unseen tasks and $90.0\%$ on seen tasks, yielding
$68.8\%$ overall (Table~\ref{tab:main}).
Human demonstrations are excluded from our additional context--execution supervision. Performance on seen tasks demonstrates transfer to a held-out demonstration source, while success on held-out tasks additionally tests task generalization. These observations support transferable task-conditioning capabilities beyond the context sources used in paired training.

\noindent\textbf{Unseen- and seen-task performance.}
Across context types, \method{} improves unseen-task success from OpenWAM-Alpha's $42.3\%$ to $58.3\%$, with the largest gains on \texttt{stamp\_seal} and \texttt{place\_object\_scale}. Meanwhile, our model maintains strong performance on seen tasks, further improving success from $73.3\%$ to $76.7\%$. In comparison, Zero-WAM achieves competitive performance on unseen tasks ($52.1\%$) but struggles on seen tasks ($19.4\%$). Across all eight tasks, \method{} improves overall success from $54.0\%$ to $65.2\%$ over OpenWAM-Alpha.


\subsection{Ablations and Comparative Studies}
\label{sec:ablations}

\begin{figure}[t]
\centering
\includegraphics[
width=\columnwidth,
height=3.5in,
keepaspectratio
]{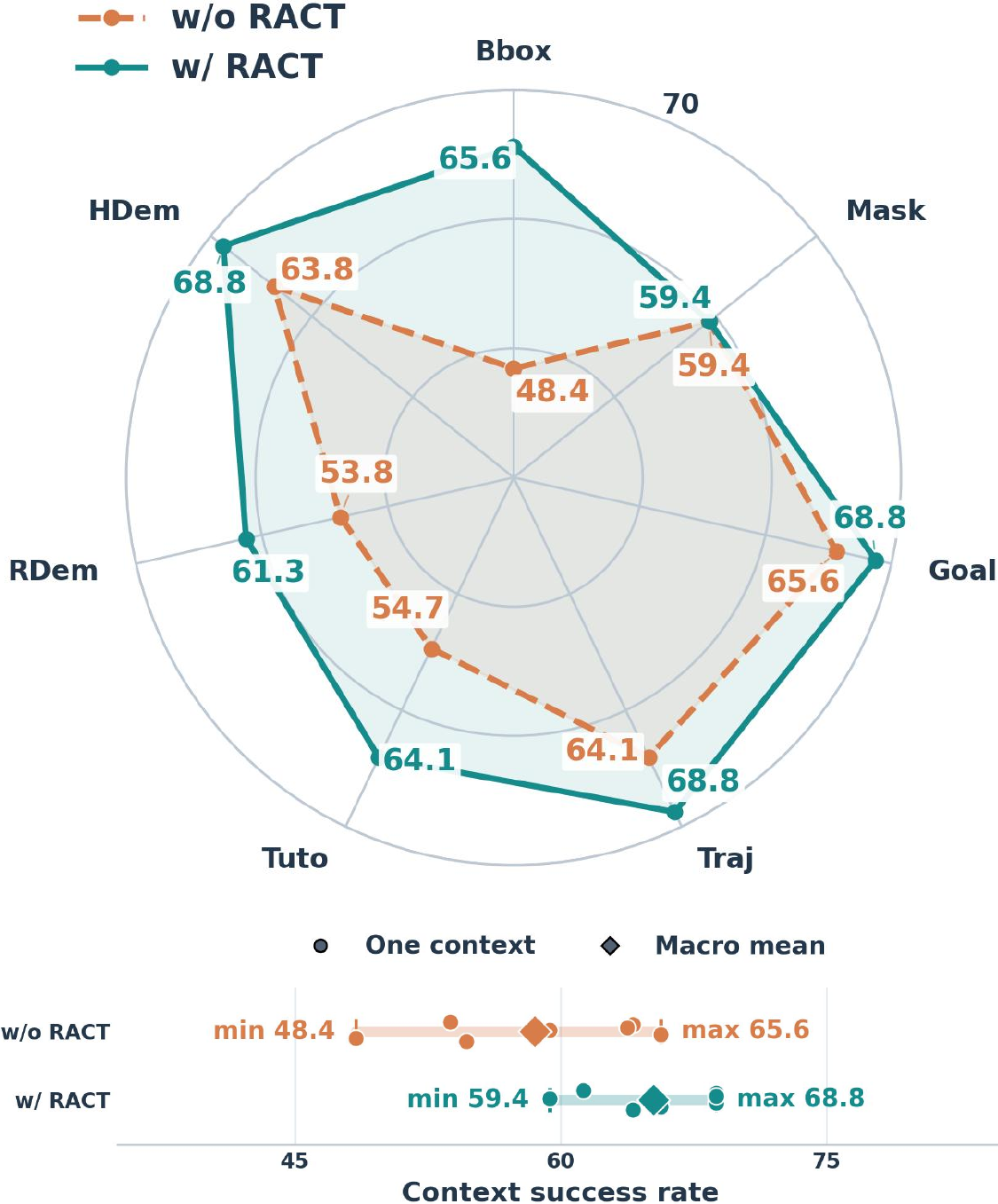}
\caption{\textbf{RACT ablation across context types.} 
Success rates (\%) with and without RACT over the same five unseen and three seen RoboTwin tasks. Diamonds in the lower panel indicate the unweighted mean across context types.
}
\label{fig:ract}
\end{figure}

\noindent\textbf{Effect of RACT.}
\label{sec:meta-ablation}
We compare \method{} with and without RACT. Table~\ref{tab:ract-ablation} shows an increase in overall success from 58.5\% to 65.2\%, with larger gains on unseen than seen tasks. 
Figure~\ref{fig:ract} shows improvements in six of the seven context types, including human demonstrations
($63.8\%$ to $68.8\%$).
The more even radar profile and tighter success-rate distribution indicate stronger and more balanced performance across context types, consistent with RACT's goal of coordinated cross-context learning.
We isolate masked-response anchoring in Sec.~\ref{sec:paired}.

\begin{table}[t]
\centering
\caption{\textbf{RACT ablation.} Success rates (\%) on unseen and seen tasks. The text-conditioned OpenWAM-Alpha baseline is included for reference. The last two rows compare context training without and with RACT.}
\label{tab:ract-ablation}
\begingroup
\footnotesize
\setlength{\tabcolsep}{3.0pt}
\renewcommand{\arraystretch}{1.12}
\begin{tabular*}{\columnwidth}
{@{\extracolsep{\fill}}lccc@{}}
\toprule
Configuration & Unseen & Seen & Overall \\
\midrule
OpenWAM-Alpha & 42.3 & 73.3 & 54.0 \\
\quad + Context training w/o RACT
 & 49.7 & 73.3 & 58.5 \\
\quad + Context training w/ RACT
 & \textbf{58.3} & \textbf{76.7} & \textbf{65.2} \\
\bottomrule
\end{tabular*}
\endgroup
\end{table}

\begin{figure}[!htb]
\centering
\includegraphics[width=\columnwidth]{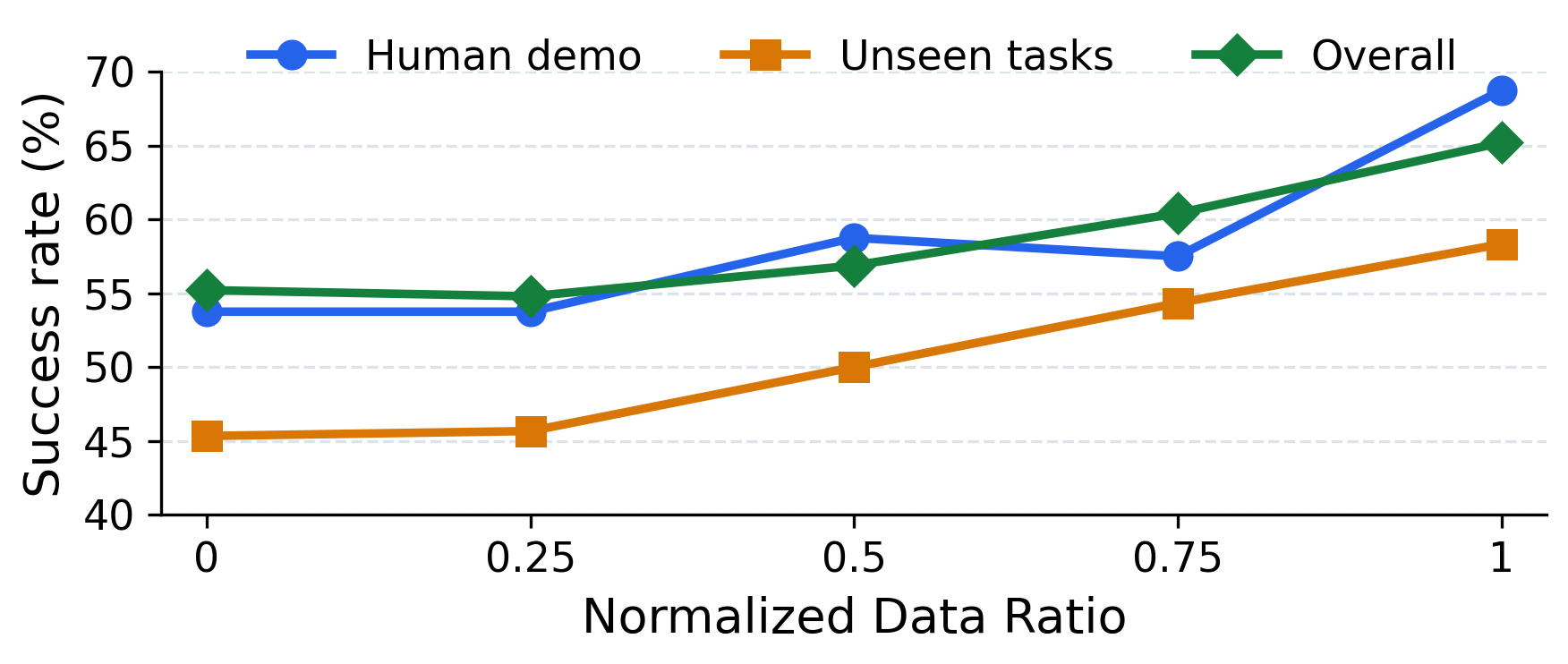}
\caption{\textbf{Scaling \contextdata{}.}
RoboTwin post-training is fixed. Curves report human-demo success over all eight tasks, and aggregate success over unseen tasks or all tasks.}
\label{fig:scaling}
\end{figure}

\begin{figure*}[!t]
\centering
\includegraphics[width=\textwidth]{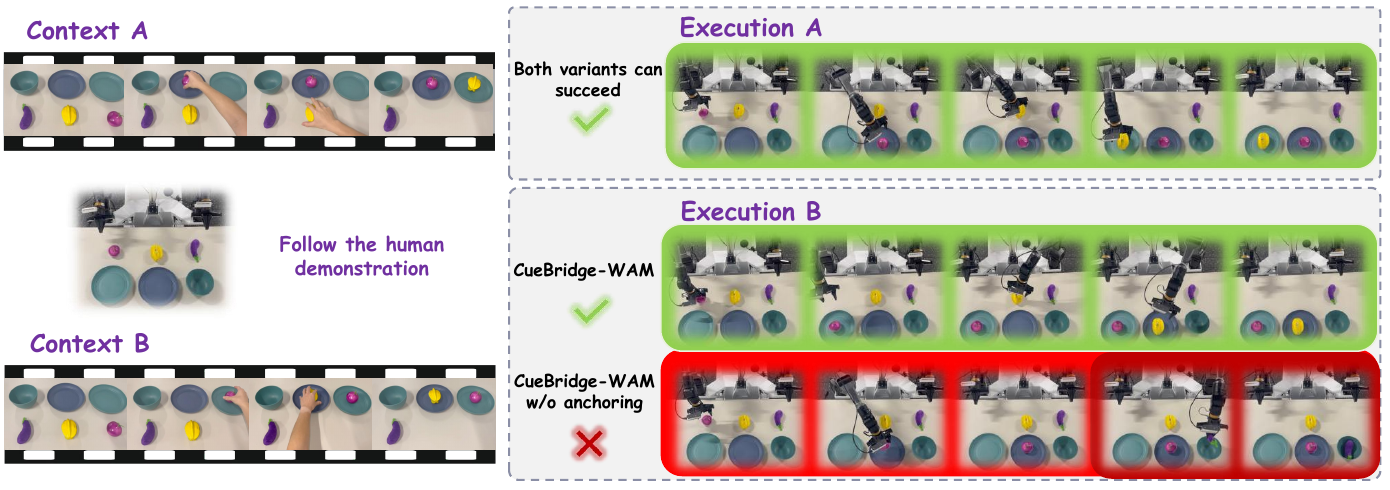}
\caption{\textbf{Context-dependent goal switching on a real robot.} 
In this example, both variants complete Task A, but only full \method{} completes Task B under Context B. Green denotes correct execution. For the failed Context-B rollout, light red marks a Task-A-consistent prefix and dark red marks subsequent manipulation of the object nearest to the gripper.}
\label{fig:paired}
\end{figure*}

\noindent\textbf{Beyond robot demonstrations.}
\label{sec:svc-ablation}
Since robot and human demonstrations share a video-based format, we investigate whether image-based contexts (IBCs) provide additional benefits for human-demonstration transfer. We compare \method{} with and without IBC supervision, with RACT disabled in both variants. Without IBCs, the corresponding training samples use default task instructions in both stages, while robot demonstrations remain unchanged. Across the same eight tasks, IBC supervision improves human-demonstration success from $51.3\%$ to $63.8\%$ (Table~\ref{tab:ibc-ablation}), suggesting that diverse image-based contexts facilitate transfer beyond robot-demonstration supervision alone.

\begin{table}[t]
\centering
\caption{\textbf{Image-based context analysis.}
Task-macro success (\%) across eight tasks under robot
and human demonstrations. RACT is disabled in both variants.}
\label{tab:ibc-ablation}
\begingroup
\footnotesize
\setlength{\tabcolsep}{3.0pt}
\renewcommand{\arraystretch}{1.12}
\begin{tabular*}{\columnwidth}
{@{\extracolsep{\fill}}lcc@{}}
\toprule
Variant & Robot demo & Human demo \\
\midrule
Robot demo + task instructions & 52.5 & 51.3 \\
Robot demo + IBCs  & 53.8 & 63.8 \\
$\Delta$ Improvement & \textbf{+1.3} & \textbf{+12.5} \\
\bottomrule
\end{tabular*}
\endgroup
\end{table}


\noindent\textbf{\contextdata{} Data Scaling Analysis.}
\label{sec:scaling}
The reusable construction pipeline enables context supervision to be extended to additional robot episodes. We examine whether increasing the resulting training-data coverage improves generalization.
We vary the fraction of \contextdata{} used for first-stage training from $0.0\%$ to $100.0\%$, while keeping RoboTwin post-training fixed.
Figure~\ref{fig:scaling} shows overall improvements in unseen-task, aggregate, and human-demonstration success as data coverage increases, despite minor fluctuations. 
These results support scaling low-cost, robot-derived context supervision to improve both task generalization and transfer to human demonstrations.


\subsection{Real-World Evaluation}
\label{sec:paired}


\noindent\textbf{Paired-scene protocol.}
For each initial scene $i$, contexts $c_i^A$ and $c_i^B$ specify different objects or destinations.
We evaluate the two \method{} variants separately under seven context types, holding the type and outer prompt fixed within each pair. OpenWAM-Alpha instead receives goal-specific text instructions. Full \method{} and its variant without masked-response anchoring ($\kappa=0$) share the remaining training and evaluation settings.

\noindent\textbf{Quantitative comparison.} We report rollout success rate (SR) and \emph{goal-pair inconsistency rate} (GPIR). Each model is evaluated on 126 rollouts, forming 63 within-type goal pairs. Let $R$ be the number of evaluated rollouts and $P$ the number of complete goal pairs. Let $y_r\in\{0,1\}$ indicate whether rollout $r$ completes its requested goal, and let $y_p^A,y_p^B$ denote the two outcomes in pair $p$. We compute
\begin{equation}
\begin{aligned}
\mathrm{SR}
=\frac{100}{R}\sum_{r=1}^{R}y_r, \quad
\mathrm{GPIR}
=\frac{100}{P}\sum_{p=1}^{P}
\left|y_p^A-y_p^B\right|.
\end{aligned}
\label{eq:pairsr}
\end{equation}
GPIR measures cases in which the model succeeds for one goal but fails for another under the same initial scene and context type. It characterizes inconsistent goal-conditioned execution despite demonstrated success on one member of the pair.
Compared with the variant without anchoring, full \method{} achieves higher SR and lower GPIR (Table~\ref{tab:paired}), indicating more accurate responses to context-specified goals. 
Together with the qualitative example in Figure~\ref{fig:paired}, these results support the role of masked-response anchoring in improving goal-conditioned execution under matched initial scenes.

\begin{table}[t]
\centering
\caption{\textbf{Real-robot paired-scene evaluation.} 
Our variants use seven context types. OpenWAM-Alpha uses text instructions. SR and GPIR measure rollout success and paired-goal inconsistency, respectively. A dash denotes an unreported metric.
}
\label{tab:paired}
\begingroup
\footnotesize
\setlength{\tabcolsep}{4.0pt}
\renewcommand{\arraystretch}{1.12}
\begin{tabular*}{\columnwidth}
{@{\extracolsep{\fill}}lcc@{}}
\toprule
Model & SR $\uparrow$ & GPIR $\downarrow$ \\
\midrule
OpenWAM-Alpha & 31.7 & - \\
\method{} w/o anchoring & 41.3 & 41.3 \\
\method{} & 44.4 & 34.9 \\
\bottomrule
\end{tabular*}
\endgroup
\end{table}

\noindent\textbf{Qualitative behavior.}
Figure~\ref{fig:paired} compares the two \method{} variants under human demonstrations specifying different goals from the same initial scene. Both variants complete Task A. 
But only full \method{} completes Task B under Context B. Without anchoring, execution initially follows a Task-A-like sequence and then manipulates the object nearest to the gripper.

\section{Conclusion}
\label{sec:conclusion}
We presented \method{}, a world--action model that supports diverse task contexts and follows human demonstrations without additional human--robot paired training. A reusable, relatively low-cost pipeline constructs six context types from existing robot executions, while shared task-context memory and RACT support coordinated multi-context learning. Experiments show human-demonstration transfer, generalization to tasks held out from post-training, more balanced cross-context performance with RACT, and benefits from IBC supervision for human-demonstration transfer beyond robot videos alone. Real-robot trials show lower
goal-pair inconsistency and modest success gains with anchoring. Together, scalable context construction and coordinated multi-context learning offer a practical route to broader robotic in-context learning.
{
    \small
    \bibliographystyle{ieeenat_fullname}
    \bibliography{main}

@inproceedings{zitkovich2023rt2,
  title     = {{RT-2}: Vision-Language-Action Models Transfer Web Knowledge to Robotic Control},
  author    = {Zitkovich, Brianna and Yu, Tianhe and Xu, Sichun and Xu, Peng and Xiao, Ted and Xia, Fei and Wu, Jialin and Wohlhart, Paul and Welker, Stefan and Wahid, Ayzaan and Vuong, Quan and Vanhoucke, Vincent and Tran, Huong and Soricut, Radu and Singh, Anikait and Singh, Jaspiar and Sermanet, Pierre and Sanketi, Pannag R. and Salazar, Grecia and Ryoo, Michael S. and Reymann, Krista and Rao, Kanishka and Pertsch, Karl and Mordatch, Igor and Michalewski, Henryk and Lu, Yao and Levine, Sergey and Lee, Lisa and Lee, Tsang-Wei Edward and Leal, Isabel and Kuang, Yuheng and Kalashnikov, Dmitry and Julian, Ryan and Joshi, Nikhil J. and Irpan, Alex and Ichter, Brian and Hsu, Jasmine and Herzog, Alexander and Hausman, Karol and Gopalakrishnan, Keerthana and Fu, Chuyuan and Florence, Pete and Finn, Chelsea and Dubey, Kumar Avinava and Driess, Danny and Ding, Tianli and Choromanski, Krzysztof Marcin and Chen, Xi and Chebotar, Yevgen and Carbajal, Justice and Brown, Noah and Brohan, Anthony and Arenas, Montserrat Gonzalez and Han, Kehang},
  booktitle = {Proceedings of the 7th Conference on Robot Learning},
  series    = {Proceedings of Machine Learning Research},
  volume    = {229},
  pages     = {2165--2183},
  publisher = {PMLR},
  year      = {2023}
}

@inproceedings{kim2025openvla,
  title     = {{OpenVLA}: An Open-Source Vision-Language-Action Model},
  author    = {Kim, Moo Jin and Pertsch, Karl and Karamcheti, Siddharth and Xiao, Ted and Balakrishna, Ashwin and Nair, Suraj and Rafailov, Rafael and Foster, Ethan P. and Sanketi, Pannag R. and Vuong, Quan and Kollar, Thomas and Burchfiel, Benjamin and Tedrake, Russ and Sadigh, Dorsa and Levine, Sergey and Liang, Percy and Finn, Chelsea},
  booktitle = {Proceedings of the 8th Conference on Robot Learning},
  series    = {Proceedings of Machine Learning Research},
  volume    = {270},
  pages     = {2679--2713},
  publisher = {PMLR},
  year      = {2025}
}

@inproceedings{black2025pi0,
  title     = {{$\pi_0$}: A Vision-Language-Action Flow Model for General Robot Control},
  author    = {Kevin Black and Noah Brown and Danny Driess and Adnan Esmail and Michael Robert Equi and Chelsea Finn and Niccolo Fusai and Lachy Groom and Karol Hausman and Brian Ichter and Szymon Jakubczak and Tim Jones and Liyiming Ke and Sergey Levine and Adrian Li-Bell and Mohith Mothukuri and Suraj Nair and Karl Pertsch and Lucy Xiaoyang Shi and Laura Smith and James Tanner and Quan Vuong and Anna Walling and Haohuan Wang and Ury Zhilinsky},
  booktitle = {Proceedings of Robotics: Science and Systems},
  year      = {2025},
  doi       = {10.15607/RSS.2025.XXI.010}
}

@article{ye2026dreamzero,
  title         = {World Action Models are Zero-shot Policies},
  author        = {Seonghyeon Ye and Yunhao Ge and Kaiyuan Zheng and Shenyuan Gao and Sihyun Yu and George Kurian and Suneel Indupuru and You Liang Tan and Chuning Zhu and Jiannan Xiang and Ayaan Malik and Kyungmin Lee and William Liang and Nadun Ranawaka and Jiasheng Gu and Yinzhen Xu and Guanzhi Wang and Fengyuan Hu and Avnish Narayan and Johan Bjorck and Jing Wang and Gwanghyun Kim and Dantong Niu and Ruijie Zheng and Yuqi Xie and Jimmy Wu and Qi Wang and Ryan Julian and Danfei Xu and Yilun Du and Yevgen Chebotar and Scott Reed and Jan Kautz and Yuke Zhu and Linxi {``Jim''} Fan and Joel Jang},
  journal       = {arXiv preprint arXiv:2602.15922},
  year          = {2026},
  eprint        = {2602.15922},
  archivePrefix = {arXiv},
  primaryClass  = {cs.RO}
}

@article{wang2026openwam,
  title         = {{OpenWAM}: An Open, Modular Exploration Towards Systematic World-Action Model Pretraining},
  author        = {Yuran Wang and Siqiao Huang and Mingleyang Li and Chenhao Zhang and Jiaqi Liang and Weiyang Jin and Yue Chen and Xuemin Chi and Donghao Zhou and Qize Yu and Yu-Kai Wang and Yuhan Rui and Shenzhe Yao and Zhen Yuan and Zhenhao Shen and Kefei Zhu and Zijie Zhu and Ning Gao and Xiaowei Chi and Guanqi He and Shanghang Zhang and Hao Dong and Lin Shao and Hang Zhao},
  journal       = {arXiv preprint arXiv:2609.07398},
  year          = {2026},
  eprint        = {2609.07398},
  archivePrefix = {arXiv},
  primaryClass  = {cs.RO}
}

@article{zhou2026zerowam,
  title         = {{Zero-WAM}: In-Context World-Action Modeling from Human Videos for Open-Ended Task Generalization},
  author        = {Jiaming Zhou and Qihang Zhang and Gangwei Xu and Cunxin Fan and Yujie Zhao and Ruilin Wang and Yiming Luo and Shuai Yang and Xing Zhu and Yujun Shen and Junwei Liang and Yinghao Xu},
  journal       = {arXiv preprint arXiv:2608.26103},
  year          = {2026},
  eprint        = {2608.26103},
  archivePrefix = {arXiv},
  primaryClass  = {cs.RO}
}

@article{chen2026host,
  title         = {{HOST}: Robots Acquire Manipulation Skills in Seconds from a Single Human Video},
  author        = {Guangyan Chen and Meiling Wang and Te Cui and Zichen Zhou and Qi Shao and Shalfun Li and Hang Su and Roy Gan and Hao Wang and Mengyin Fu and Yi Yang and Yufeng Yue},
  journal       = {arXiv preprint arXiv:2607.20033},
  year          = {2026},
  eprint        = {2607.20033},
  archivePrefix = {arXiv},
  primaryClass  = {cs.RO}
}

@inproceedings{jiang2023vima,
  title     = {{VIMA}: Robot Manipulation with Multimodal Prompts},
  author    = {Jiang, Yunfan and Gupta, Agrim and Zhang, Zichen and Wang, Guanzhi and Dou, Yongqiang and Chen, Yanjun and Fei-Fei, Li and Anandkumar, Anima and Zhu, Yuke and Fan, Linxi},
  booktitle = {Proceedings of the 40th International Conference on Machine Learning},
  series    = {Proceedings of Machine Learning Research},
  volume    = {202},
  pages     = {14975--15022},
  publisher = {PMLR},
  year      = {2023}
}

@inproceedings{gu2024rttrajectory,
  title = {{RT-Trajectory}: Robotic Task Generalization via Hindsight Trajectory Sketches},
  author    = {Jiayuan Gu and Sean Kirmani and Paul Wohlhart and Yao Lu and Montserrat Gonzalez Arenas and Kanishka Rao and Wenhao Yu and Chuyuan Fu and Keerthana Gopalakrishnan and Zhuo Xu and Priya Sundaresan and Peng Xu and Hao Su and Karol Hausman and Chelsea Finn and Quan Vuong and Ted Xiao},
  booktitle = {The Twelfth International Conference on Learning Representations},
  year      = {2024}
}

@article{fan2025interleavevla,
  title         = {{Interleave-VLA}: Enhancing Robot Manipulation with Interleaved Image-Text Instructions},
  author        = {Cunxin Fan and Xiaosong Jia and Yihang Sun and Yixiao Wang and Jianglan Wei and Ziyang Gong and Xiangyu Zhao and Masayoshi Tomizuka and Xue Yang and Junchi Yan and Mingyu Ding},
  journal       = {arXiv preprint arXiv:2505.02152},
  year          = {2025},
  eprint        = {2505.02152},
  archivePrefix = {arXiv},
  primaryClass  = {cs.RO}
}

@article{wu2026robocoin,
  title         = {{RoboCOIN}: An Open-Sourced Bimanual Robotic Data Collection for Integrated Manipulation},
  author        = {Shihan Wu and Xuecheng Liu and Shaoxuan Xie and Pengwei Wang and Xinghang Li and Bowen Yang and Zhe Li and Kai Zhu and Hongyu Wu and Yiheng Liu and Zhaoye Long and Runtian Xu and Yue Wang and Chong Liu and Dihan Wang and Ziqiang Ni and Xiang Yang and You Liu and Ruoxuan Feng and Lei Zhang and Denghang Huang and Chenghao Jin and Anlan Yin and Xinlong Wang and Zhenguo Sun and Junkai Zhao and Mengfei Du and Mingyu Cao and Xiansheng Chen and Hongyang Cheng and Xiaojie Zhang and Yankai Fu and Ning Chen and Cheng Chi and Sixiang Chen and Huaihai Lyu and Xiaoshuai Hao and Yequan Wang and Bo Lei and Dong Liu and Xi Yang and Yance Jiao and Tengfei Pan and Yunyan Zhang and Songjing Wang and Ziqian Zhang and Xu Liu and Ji Zhang and Caowei Meng and Zhizheng Zhang and Jiyang Gao and Song Wang and Xiaokun Leng and Zhiqiang Xie and Zhenzhen Zhou and Peng Huang and Wu Yang and Yandong Guo and Yichao Zhu and Suibing Zheng and Hao Cheng and Xinmin Ding and Yang Yue and Huanqian Wang and Chi Chen and Jingrui Pang and YuXi Qian and Haoran Geng and Lianli Gao and Haiyuan Li and Bin Fang and Gao Huang and Yaodong Yang and Hao Dong and He Wang and Hang Zhao and Yadong Mu and Di Hu and Hao Zhao and Tiejun Huang and Shanghang Zhang and Yonghua Lin and Zhongyuan Wang and Guocai Yao},
  journal       = {arXiv preprint arXiv:2511.17441},
  year          = {2026},
  eprint        = {2511.17441},
  archivePrefix = {arXiv},
  primaryClass  = {cs.RO}
}

@inproceedings{wu2025robomind,
  title     = {{RoboMIND}: Benchmark on Multi-embodiment Intelligence Normative Data for Robot Manipulation},
  author    = {Kun Wu and Chengkai Hou and Jiaming Liu and Zhengping Che and Xiaozhu Ju and Zhuqin Yang and Meng Li and Yinuo Zhao and Zhiyuan Xu and Guang Yang and Shichao Fan and Xinhua Wang and Fei Liao and Zhen Zhao and Guangyu Li and Zhao Jin and Lecheng Wang and Jilei Mao and Ning Liu and Pei Ren and Qiang Zhang and Yaoxu Lyu and Mengzhen Liu and Jingyang He and Yulin Luo and Zeyu Gao and Chenxuan Li and Chenyang Gu and Yankai Fu and Di Wu and Xingyu Wang and Sixiang Chen and Zhenyu Wang and Pengju An and Siyuan Qian and Shanghang Zhang and Jian Tang},
  booktitle = {Proceedings of Robotics: Science and Systems},
  year      = {2025},
  doi       = {10.15607/RSS.2025.XXI.152}
}

@article{chen2025robotwin2,
  title         = {{RoboTwin 2.0}: A Scalable Data Generator and Benchmark with Strong Domain Randomization for Robust Bimanual Robotic Manipulation},
  author        = {Tianxing Chen and Zanxin Chen and Baijun Chen and Zijian Cai and Yibin Liu and Zixuan Li and Qiwei Liang and Xianliang Lin and Yiheng Ge and Zhenyu Gu and Weiliang Deng and Yubin Guo and Tian Nian and Xuanbing Xie and Qiangyu Chen and Kailun Su and Tianling Xu and Guodong Liu and Mengkang Hu and Huan-ang Gao and Kaixuan Wang and Zhixuan Liang and Yusen Qin and Xiaokang Yang and Ping Luo and Yao Mu},
  journal       = {arXiv preprint arXiv:2506.18088},
  year          = {2025},
  eprint        = {2506.18088},
  archivePrefix = {arXiv},
  primaryClass  = {cs.RO}
}

@article{jain2024vid2robot,
 title={{Vid2Robot}: End-to-end Video-conditioned Policy Learning with Cross-Attention Transformers},
 author={Vidhi Jain and Maria Attarian and Nikhil J. Joshi and Ayzaan Wahid and Danny Driess and Quan Vuong and Pannag R. Sanketi and Pierre Sermanet and Stefan Welker and Christine Chan and Igor Gilitschenski and Yonatan Bisk and Debidatta Dwibedi},
 journal={arXiv preprint arXiv:2403.12943}, year={2024}
}

@article{xie2025human2robot,
 title={{Human2Robot}: Learning Robot Actions from Paired Human-Robot Videos},
 author={Sicheng Xie and Haidong Cao and Zejia Weng and Zhen Xing and Haoran Chen and Shiwei Shen and Jiaqi Leng and Zuxuan Wu and Yu-Gang Jiang},
 journal={arXiv preprint arXiv:2502.16587}, year={2025}
}

@article{hu2022lora,
 title={{LoRA}: Low-Rank Adaptation of Large Language Models},
 author={Edward J. Hu and Yelong Shen and Phillip Wallis and Zeyuan Allen-Zhu and Yuanzhi Li and Shean Wang and Lu Wang and Weizhu Chen},
 journal={arXiv preprint arXiv:2106.09685}, year={2021}
}

@article{liu2024groundingdino,
 title={{Grounding DINO}: Marrying {DINO} with Grounded Pre-Training for Open-Set Object Detection},
 author={Shilong Liu and Zhaoyang Zeng and Tianhe Ren and Feng Li and Hao Zhang and Jie Yang and Qing Jiang and Chunyuan Li and Jianwei Yang and Hang Su and Jun Zhu and Lei Zhang},
 journal={arXiv preprint arXiv:2303.05499}, year={2024}
}

@inproceedings{kirillov2023segment,
 title={Segment Anything},
 author={Alexander Kirillov and Eric Mintun and Nikhila Ravi and Hanzi Mao and Chloe Rolland and Laura Gustafson and Tete Xiao and Spencer Whitehead and Alexander C. Berg and Wan-Yen Lo and Piotr Doll{\'a}r and Ross Girshick},
 booktitle={Proceedings of the IEEE/CVF International Conference on Computer Vision},
 pages={4015--4026}, year={2023}
}

@article{chung2023unimax,
 title={{UniMax}: Fairer and More Effective Language Sampling for Large-Scale Multilingual Pretraining},
 author={Hyung Won Chung and Noah Constant and Xavier Garcia and Adam Roberts and Yi Tay and Sharan Narang and Orhan Firat},
 journal={arXiv preprint arXiv:2304.09151}, year={2023}
}

@article{wan2025wan,
 title={{Wan}: Open and Advanced Large-Scale Video Generative Models},
 author={{Team Wan} and Ang Wang and Baole Ai and Bin Wen and Chaojie Mao and Chen-Wei Xie and Di Chen and Feiwu Yu and Haiming Zhao and Jianxiao Yang and Jianyuan Zeng and Jiayu Wang and Jingfeng Zhang and Jingren Zhou and Jinkai Wang and Jixuan Chen and Kai Zhu and Kang Zhao and Keyu Yan and Lianghua Huang and Mengyang Feng and Ningyi Zhang and Pandeng Li and Pingyu Wu and Ruihang Chu and Ruili Feng and Shiwei Zhang and Siyang Sun and Tao Fang and Tianxing Wang and Tianyi Gui and Tingyu Weng and Tong Shen and Wei Lin and Wei Wang and Wei Wang and Wenmeng Zhou and Wente Wang and Wenting Shen and Wenyuan Yu and Xianzhong Shi and Xiaoming Huang and Xin Xu and Yan Kou and Yangyu Lv and Yifei Li and Yijing Liu and Yiming Wang and Yingya Zhang and Yitong Huang and Yong Li and You Wu and Yu Liu and Yulin Pan and Yun Zheng and Yuntao Hong and Yupeng Shi and Yutong Feng and Zeyinzi Jiang and Zhen Han and Zhi-Fan Wu and Ziyu Liu},
 journal={arXiv preprint arXiv:2503.20314}, year={2025}
}

@article{hou2026robomind2,
 title={{RoboMIND 2.0}: A Multimodal, Bimanual Mobile Manipulation Dataset for Generalizable Embodied Intelligence},
 author={Chengkai Hou and Kun Wu and Jiaming Liu and Zhengping Che and Di Wu and Fei Liao and Guangrun Li and Jingyang He and Qiuxuan Feng and Zhao Jin and Chenyang Gu and Zhuoyang Liu and Nuowei Han and Xiangju Mi and Yaoxu Lv and Yankai Fu and Gaole Dai and Langzhe Gu and Tao Li and Yuheng Zhang and Yixue Zhang and Xinhua Wang and Shichao Fan and Meng Li and Zhen Zhao and Ning Liu and Zhiyuan Xu and Pei Ren and Junjie Ji and Haonan Liu and Kuan Cheng and Shanghang Zhang and Jian Tang},
 journal={arXiv preprint arXiv:2512.24653}, year={2026}
}

@article{li2026lingbotva,
  title         = {Causal World Modeling for Robot Control},
  author        = {Li, Lin and Zhang, Qihang and Luo, Yiming and Yang, Shuai and Wang, Ruilin and Han, Fei and Yu, Mingrui and Gao, Zelin and Xue, Nan and Zhu, Xing and Shen, Yujun and Xu, Yinghao},
  journal       = {arXiv preprint arXiv:2601.21998},
  year          = {2026},
  eprint        = {2601.21998},
  archivePrefix = {arXiv},
  primaryClass  = {cs.RO},
  url           = {https://arxiv.org/abs/2601.21998}
}

@inproceedings{brown2020language,
  title     = {Language Models are Few-Shot Learners},
  author    = {Brown, Tom and Mann, Benjamin and Ryder, Nick and
               Subbiah, Melanie and Kaplan, Jared D. and
               Dhariwal, Prafulla and Neelakantan, Arvind and
               Shyam, Pranav and Sastry, Girish and Askell, Amanda and
               Agarwal, Sandhini and Herbert-Voss, Ariel and
               Krueger, Gretchen and Henighan, Tom and Child, Rewon and
               Ramesh, Aditya and Ziegler, Daniel and Wu, Jeffrey and
               Winter, Clemens and Hesse, Chris and Chen, Mark and
               Sigler, Eric and Litwin, Mateusz and Gray, Scott and
               Chess, Benjamin and Clark, Jack and Berner, Christopher and
               McCandlish, Sam and Radford, Alec and Sutskever, Ilya and
               Amodei, Dario},
  booktitle = {Advances in Neural Information Processing Systems},
  volume    = {33},
  year      = {2020},
  url       = {https://proceedings.neurips.cc/paper/2020/hash/1457c0d6bfcb4967418bfb8ac142f64a-Abstract.html}
}

@inproceedings{alayrac2022flamingo,
  title     = {{Flamingo}: a Visual Language Model for Few-Shot Learning},
  author    = {Alayrac, Jean-Baptiste and Donahue, Jeff and Luc, Pauline and
               Miech, Antoine and Barr, Iain and Hasson, Yana and
               Lenc, Karel and Mensch, Arthur and Millican, Katherine and
               Reynolds, Malcolm and Ring, Roman and Rutherford, Eliza and
               Cabi, Serkan and Han, Tengda and Gong, Zhitao and
               Samangooei, Sina and Monteiro, Marianne and
               Menick, Jacob L. and Borgeaud, Sebastian and Brock, Andy and
               Nematzadeh, Aida and Sharifzadeh, Sahand and
               Bi{\'n}kowski, Miko{\l}aj and Barreira, Ricardo and
               Vinyals, Oriol and Zisserman, Andrew and
               Simonyan, Kar{\'e}n},
  booktitle = {Advances in Neural Information Processing Systems},
  volume    = {35},
  year      = {2022},
  url       = {https://proceedings.neurips.cc/paper_files/paper/2022/hash/960a172bc7fbf0177ccccbb411a7d800-Abstract-Conference.html}
}

@inproceedings{liang2026pixelvla,
  title     = {{PixelVLA}: Advancing Pixel-level Understanding in
               Vision-Language-Action Model},
  author    = {Liang, Wenqi and Sun, Gan and He, Yao and Dong, Jiahua and
               Dai, Suyan and Laptev, Ivan and Khan, Salman and Cong, Yang},
  booktitle = {International Conference on Learning Representations},
  year      = {2026},
  url       = {https://openreview.net/forum?id=7M6ryCABIc}
}

@article{fu2024icrt,
  title         = {In-Context Imitation Learning via Next-Token Prediction},
  author        = {Fu, Letian and Huang, Huang and Datta, Gaurav and
                   Chen, Lawrence Yunliang and Panitch, William Chung-Ho and
                   Liu, Fangchen and Li, Hui and Goldberg, Ken},
  journal       = {arXiv preprint arXiv:2408.15980},
  year          = {2024},
  eprint        = {2408.15980},
  archivePrefix = {arXiv},
  primaryClass  = {cs.RO},
  url           = {https://arxiv.org/abs/2408.15980}
}

@inproceedings{vosylius2025instant,
  title     = {{Instant Policy}: In-Context Imitation Learning via
               Graph Diffusion},
  author    = {Vosylius, Vitalis and Johns, Edward},
  booktitle = {International Conference on Learning Representations},
  year      = {2025},
  url       = {https://openreview.net/forum?id=je3GZissZc}
}

@article{jiang2026robottt,
  title         = {{RoboTTT}: Context Scaling for Robot Policies},
  author        = {Jiang, Yunfan and Chebotar, Yevgen and Zheng, Ruijie and
                   Hu, Fengyuan and Ge, Yunhao and Wu, Jimmy and
                   Dai, Tianyuan and Reed, Scott and Fei-Fei, Li and
                   Zhu, Yuke and Fan, Linxi {``Jim''}},
  journal       = {arXiv preprint arXiv:2607.15275},
  year          = {2026},
  eprint        = {2607.15275},
  archivePrefix = {arXiv},
  primaryClass  = {cs.RO},
  url           = {https://arxiv.org/abs/2607.15275}
}

@misc{qwen2026qwen38max,
  author       = {{Qwen Team}},
  title        = {{Qwen3.8-Max}: A New Bar for Coding and Cowork},
  year         = {2026},
  month        = aug,
  howpublished = {\url{https://qwen.ai/blog?id=qwen3.8}},
  note         = {Accessed: 2026-11-15}
}

@misc{openai2026gpt61sol,
  author       = {{OpenAI}},
  title        = {Introducing {GPT-6.1 Sol}},
  year         = {2026},
  howpublished = {\url{https://openai.com/index/introducing-gpt-6-1-sol/}},
  note         = {Accessed: 2026-11-15}
}

@inproceedings{shen2025videovla,
  title     = {{VideoVLA}: Video Generators Can Be Generalizable Robot Manipulators},
  author    = {Shen, Yichao and Wei, Fangyun and Du, Zhiying and Liang, Yaobo and Lu, Yan and Yang, Jiaolong and Zheng, Nanning and Guo, Baining},
  booktitle = {Advances in Neural Information Processing Systems},
  volume    = {38},
  year      = {2025},
  url       = {https://proceedings.neurips.cc/paper_files/paper/2025/hash/89a3b655a8b68ae1c76b768152c9c19d-Abstract-Conference.html}
}

@inproceedings{jang2022bcz,
  title     = {{BC-Z}: Zero-Shot Task Generalization with Robotic Imitation Learning},
  author    = {Jang, Eric and Irpan, Alex and Khansari, Mohi and Kappler, Daniel and Ebert, Frederik and Lynch, Corey and Levine, Sergey and Finn, Chelsea},
  booktitle = {Proceedings of the 5th Conference on Robot Learning},
  series    = {Proceedings of Machine Learning Research},
  volume    = {164},
  pages     = {991--1002},
  publisher = {PMLR},
  year      = {2022},
  url       = {https://proceedings.mlr.press/v164/jang22a.html}
}

@inproceedings{zheng2025tracevla,
  title     = {{TraceVLA}: Visual Trace Prompting Enhances Spatial-Temporal Awareness for Generalist Robotic Policies},
  author    = {Zheng, Ruijie and Liang, Yongyuan and Huang, Shuaiyi and Gao, Jianfeng and Daum{\'e}, III, Hal and Kolobov, Andrey and Huang, Furong and Yang, Jianwei},
  booktitle = {The Thirteenth International Conference on Learning Representations},
  year      = {2025},
  url       = {https://proceedings.iclr.cc/paper_files/paper/2025/hash/8667f264f88c7938a73a53ab01eb1327-Abstract-Conference.html}
}

@article{son2026seetraceact,
  title         = {{SeeTraceAct}: Visibility-Aware Latent Planning from Cross-Embodiment Demonstration Videos},
  author        = {Son, Jaehyeon and Kim, Junhyun and Kam, Kyle and Coholich, Jeremiah and Kim, Seok Joon and Kim, Jinhoo and Kim, Chris Dongjoo and Cho, Jaemin and Fox, Dieter and Kira, Zsolt},
  journal       = {arXiv preprint arXiv:2606.02745},
  year          = {2026},
  eprint        = {2606.02745},
  archivePrefix = {arXiv},
  primaryClass  = {cs.RO},
  url           = {https://arxiv.org/abs/2606.02745}
}

@article{zhou2026imitatorgame,
  title         = {The Imitator Game: Benchmarking Robot Imitative Ability Beyond Action Prediction},
  author        = {Zhou, Xunzhe and Cai, Yiyang and Wang, Fengyi and Ju, Ran and Ren, Hanxiang and Liu, Ruizhe and Zhang, Yu and Luo, Qian and Chen, Feng and Zhou, Pei and Ma, Yi and Yang, Yanchao},
  journal       = {arXiv preprint arXiv:2608.22301},
  year          = {2026},
  eprint        = {2608.22301},
  archivePrefix = {arXiv},
  primaryClass  = {cs.RO},
  url           = {https://arxiv.org/abs/2608.22301}
}

@inproceedings{park2026demodiffusion,
  title     = {{DemoDiffusion}: One-Shot Human Imitation Using Pre-Trained Diffusion Policy},
  author    = {Park, Sungjae and Bharadhwaj, Homanga and Tulsiani, Shubham},
  booktitle = {IEEE International Conference on Robotics and Automation (ICRA)},
  year      = {2026},
  url       = {https://demodiffusion.github.io/}
}

@article{park2026watch,
  title         = {Learning Transferable World-Action Models from Task-Paired Human Videos},
  author        = {Park, Jeongeun and Kim, Taekyung and Han, Dongyoon and Yun, Sangdoo},
  journal       = {arXiv preprint arXiv:2610.14351},
  year          = {2026},
  eprint        = {2610.14351},
  archivePrefix = {arXiv},
  url           = {https://arxiv.org/abs/2610.14351}
}

@article{pertuz2013analysis,
  author  = {Said Pertuz and Domenec Puig and Miguel Angel Garcia},
  title   = {Analysis of Focus Measure Operators for Shape-from-Focus},
  journal = {Pattern Recognition},
  volume  = {46},
  number  = {5},
  pages   = {1415--1432},
  year    = {2013},
  doi     = {10.1016/j.patcog.2012.11.011}
}
}

\clearpage
\setcounter{page}{1}
\maketitlesupplementary
This supplement provides the RACT derivation, training-data
composition, training and inference configurations, and additional
ablation results for CueBridge-WAM. We also report a context-construction
cost analysis and real-robot results by context type, present
qualitative rollouts, and discuss limitations and future work.
We use the notation and context abbreviations of the main paper.
Human demonstrations (HDem) are excluded from our additional
context-paired training and used only for evaluation.

\section{Derivation of the RACT Update}
\label{supp:derivation}


\subsection{From the source objective to Eq.~(4).}
Let $L_S^a(\bar\psi,\phi)$ be the full-context source action loss and $g_S=\nabla_\phi L_S^a(\bar\psi,\phi)$. For a small virtual displacement $\Delta$, its first-order local model is
\begin{equation}
L_S^a(\bar\psi,\phi+\Delta)
\approx L_S^a(\bar\psi,\phi)+g_S^\top\Delta.
\label{supp:eq:source_taylor}
\end{equation}
The constant $L_S^a(\bar\psi,\phi)$ does not affect the minimizer and is omitted. The linear term $g_S^\top\Delta$ therefore asks the virtual step to decrease the full-context source loss to first order.

Next, construct a matched reference $S_0$ from the same source example by masking
task-context content in both conditioning routes, while keeping the observation,
proprioception, outer prompt, structural markers, noise, timesteps, and augmentations
matched to the full-context pass. Let $f^a_{\bar\psi,\phi}(S_0)$ be the action head's prediction.
Define
\begin{equation}
F_0(\phi)=\frac{1}{\sqrt m}\operatorname{vec}_{\rm valid}
\left[f^a_{\bar\psi,\phi}(S_0)\right],\quad
J_0=\frac{\partial F_0(\phi)}{\partial\phi},
\label{supp:eq:response}
\end{equation}
where $m$ is the number of valid scalar action-output elements. The $1/\sqrt m$
normalization makes $\|F_0(\phi+\Delta)-F_0(\phi)\|^2$ correspond to a mean
squared change over valid elements; padding and invalid action coordinates are excluded.
A first-order expansion around the current parameters gives
\begin{equation}
F_0(\phi+\Delta)-F_0(\phi)
\approx J_0\Delta.
\label{supp:eq:masked_taylor}
\end{equation}
Thus $\|J_0\Delta\|^2$ is a local surrogate for how much the masked-input
response changes under the virtual update. It compares the masked response with
itself before and after the update; it does not ask the masked input to predict the
correct task action or to match the full-context response.

We combine these two local terms with a quadratic penalty on the parameter
displacement:
\begin{equation}
\begin{aligned}
\Delta^*=\arg\min_\Delta\; &g_S^\top\Delta
+\frac{1}{2\eta_{\rm in}}\|\Delta\|^2\\
&+\frac{\kappa}{2\eta_{\rm in}}\|J_0\Delta\|^2,
\quad \eta_{\rm in}>0,\;\kappa\geq0.
\end{aligned}
\label{supp:eq:quadratic}
\end{equation}
The term $\|\Delta\|^2/(2\eta_{\rm in})$ penalizes large parameter displacements. Its coefficient is chosen so that, when $\kappa=0$, the minimizer is the ordinary source step $\Delta^*=-\eta_{\rm in}g_S$. Thus, $\eta_{\rm in}$ sets the nominal step size, while $\kappa$ controls the relative penalty on changes to the masked response.

\subsection{Solving the local quadratic.}
At the minimizer $\Delta^*$, the first-order optimality condition for Eq.~\eqref{supp:eq:quadratic} is
\begin{equation}
0=g_S+\frac{1}{\eta_{\rm in}}\Delta^*
+\frac{\kappa}{\eta_{\rm in}}J_0^\top J_0\Delta^*.
\label{supp:eq:stationarity}
\end{equation}
Define $M_0=I+\kappa J_0^\top J_0$. For any nonzero $z$,
\begin{equation}
z^\top M_0z=\|z\|^2+\kappa\|J_0z\|^2>0,
\label{supp:eq:spd}
\end{equation}
so $M_0$ is positive definite and the local quadratic has a unique minimizer:
\begin{equation}
\Delta^*=-\eta_{\rm in}M_0^{-1}g_S.
\label{supp:eq:closedform}
\end{equation}

\subsection{Backpropagating through the virtual update}

RACT evaluates the virtual parameters $\phi'$ on a query
with a different context type. The resulting loss is computed
at $\phi'$, but training requires its gradient with respect
to the original parameters $\phi$:
\begin{equation}
\begin{aligned}
M = \operatorname{sg}(M_0),& \quad
\phi' = \phi-\eta_{\rm in}M^{-1}g_S,\\
L_{\rm RACT} &= L_Q^a(\bar\psi,\phi').
\end{aligned}
\label{supp:eq:stopped_metric}
\end{equation}

The metric is recomputed at each post-training step.
Stopping its gradient leaves the virtual step unchanged
but treats the current masked-response sensitivity as a fixed
reference when differentiating through that step. The query
loss can therefore provide feedback through the source
gradient $g_S$ without also differentiating the response
Jacobian $J_0$. This is a choice of backward computation,
not a requirement for solving the quadratic.

Let $q=\nabla_{\phi'}L_Q^a(\bar\psi,\phi')$ denote the query
gradient at the virtual parameters, and let
$H_S=\partial g_S/\partial\phi$. With $M$ held fixed,
the chain rule gives
\begin{equation}
\begin{aligned}
\frac{\partial\phi'}{\partial\phi}
  &= I-\eta_{\rm in}M^{-1}H_S,\\
\nabla_\phi L_{\rm RACT}
  &= q-\eta_{\rm in}H_S^\top M^{-\top}q.
\end{aligned}
\label{supp:eq:outergrad}
\end{equation}
The first term reflects the direct dependence of $\phi'$ on
$\phi$. The second accounts for how the source gradient
changes with $\phi$. Detaching the entire direction
$M^{-1}g_S$, rather than just $M$, would discard this second
term. Under Eq.~(6) of the main paper, the RACT gradient is
weighted by $\beta$ and added to the base-loss gradient.

\section{Training Data by Context Type and Source}
\label{supp:data}
Tables~\ref{supp:tab:inventory} and~\ref{supp:tab:sources} count context--execution pairs in the training manifests. A robot execution with two different contexts contributes two pairs but only one episode. The source of a pair is the dataset supplying its supervised execution, not a second episode retrieved for the tutorial or video context.

\begin{table}[tbp]
\caption{\textbf{Training pairs per context type and stage.} RoboTwin and Cobot Magic are separate post-training branches.}
\label{supp:tab:inventory}
\centering\small\setlength{\tabcolsep}{2pt}
\begin{tabular*}{\linewidth}{@{\extracolsep{\fill}}lrrr@{}}
\toprule Context & RoboCue & RoboTwin & Cobot Magic\\\midrule
Bbox & 279 & 536 & 120\\
Mask & 250 & 430 & 120\\
Goal & 266 & 332 & 120\\
Traj & 398 & 128 & 120\\
Tuto & 285 & 244 & 120\\
RDem & 306 & 480 & 120\\
HDem & 0 & 0 & 0\\\midrule
Training pairs & \textbf{1,784} & \textbf{2,150} & \textbf{720}\\
Unique episodes & 1441 & 2150 & 120\\
\bottomrule\end{tabular*}
\end{table}

\begin{table}[tbp]
\caption{\textbf{RoboCue composition by source dataset.} For each context, the two counts sum to its first-stage count in Table~\ref{supp:tab:inventory}. Source shares use 1,784 training pairs as the denominator.}
\label{supp:tab:sources}
\centering\small
\setlength{\tabcolsep}{2pt}
\begin{tabular*}{\linewidth}{@{\extracolsep{\fill}}lrr@{}}
\toprule
Context & RoboCOIN & RoboMIND \\
\midrule
Bbox & 130 & 149 \\
Mask & 110 & 140 \\
Goal & 130 & 136 \\
Traj & 380 & 18 \\
Tuto & 285 & 0 \\
RDem & 70 & 236 \\
\midrule
Training pairs & 1105 & 679 \\
Share (\%) & 61.94 & 38.06 \\
Unique episodes & 938 & 503 \\
\bottomrule
\end{tabular*}
\end{table}
RoboCOIN tutorials can use the dataset's original subtask captions and a frame near the end of each labeled step.

\section{Training and Inference Configuration}
\label{supp:configuration}
\begin{table}[tbp]
\caption{\textbf{Training configuration by stage:} first-stage RoboCue (RC), RoboTwin (RT) and Cobot Magic (CM). A dash denotes an unused setting.}
\label{supp:tab:training}
\centering\small\setlength{\tabcolsep}{2pt}
\begin{tabular*}{\linewidth}{@{\extracolsep{\fill}}lccc@{}}
\toprule Setting & RC & RT & CM\\\midrule
Initialization & \shortstack{OpenWAM-\\Alpha} & RC ckpt. & RC ckpt.\\
Epochs & 2 & 1 & 4\\
Optimizer steps & 11548 & 2391 & 8328\\
Effective batch & 192 & 192 & 192\\
Grad. accumulation & 1 & 1 & 1\\
Peak LR & $10^{-4}$ & $10^{-4}$ & $10^{-5}$\\
RACT weight $\beta$ & --- & 0.1 & 0.1\\
Virtual step $\eta_{\rm in}$ & --- & 0.01 & 0.01\\
Anchor strength $\kappa$ & --- & 1 & 1\\
RACT LoRA rank & --- & 8 & 8\\
\midrule
Optimizer & \multicolumn{3}{c}{AdamW}\\
schedule & \multicolumn{3}{c}{Linear warmup + cosine}\\
GPUs & \multicolumn{3}{c}{$8\times$ NVIDIA H20}\\
\bottomrule\end{tabular*}
\end{table}
Table~\ref{supp:tab:training} summarizes the stage-specific settings. Dataset sizes count context--execution pairs, whereas optimizer batches contain temporal windows from those executions. An epoch is one pass over the eligible windows.
In all three stages (RC, RT, and CM), the base-trainable modules are the video DiT, action DiT, proprioception encoder, and task-context conditioner, including its action-side projection. RT and CM additionally train the RACT LoRA parameters.
The video and action loss weights are $(\lambda_v,\lambda_a)=(1,1)$ in all three stages. The conditioning sequence contains 512 prompt slots and one proprioception slot before the task tokens; the action branch reads a $3072$-to-$1024$ projection of task memory. RACT adapts the key and value projections of context cross-attention in video blocks 27--28 and action blocks 28--29, using zero-based indexing. 
The masked pass replaces projected task-context content with zeros, including the contribution of content-projection biases, while retaining positional and role/type/segment embeddings and the original token mask.
The linear systems involving $M=I+\kappa J_0^\top J_0$ are solved using matrix-free conjugate gradient (CG), with at most 20 iterations per linear solve and the stopping criterion $\|r\|_2 \leq \max(10^{-8},10^{-4}\|b\|_2)$.

At inference, both simulation and real-world deployment use head, left-wrist, and right-wrist RGB views, composed into a $384\times320$ multiview canvas (height $\times$ width). Video demonstrations used as task context are sampled at a stride of 20 source frames, with a maximum of 200 sampled frames.
The model predicts chunks of 32 actions in both domains. RoboTwin evaluation executes the full chunk unless episode termination or a planning failure triggers an earlier interruption. In real-world deployment, the first 28 actions of each predicted chunk are executed at 30\,Hz before requesting a new prediction.
For the real-world experiments, we ran policy inference on two NVIDIA GeForce RTX~4090 GPUs.


\section{Ablating the Virtual Update and Anchoring on RoboTwin}
\label{supp:controls}
We evaluate two additional variants on the same eight RoboTwin tasks. Both retain the query action loss ($\beta=0.1$). The no-step variant ($\eta_{\rm in}=0$) evaluates the query at $\phi'=\phi$, skipping the virtual update in Eq.~(4) of the main paper. The unanchored variant ($\kappa=0$) retains the source step $\phi'=\phi-\eta_{\rm in}g_S$ but removes masked-response anchoring.

\begin{table*}[t]
\centering
\caption{\textbf{RACT ablations by context type on RoboTwin.}
Success rates (\%) are pooled over five held-out and three seen tasks.
Each image-based context column comprises 64 rollouts, and each
video-based context column comprises 80. Overall pools all 480 rollouts.
Bold marks the highest rate in each column.}
\label{supp:tab:controls}
\small
\setlength{\tabcolsep}{3pt}
\begin{tabular*}{\textwidth}{@{\extracolsep{\fill}}l*{8}{r}@{}}
\toprule
 & \multicolumn{5}{c}{Image-based contexts}
 & \multicolumn{2}{c}{Video-based contexts} & \\
\cmidrule(lr){2-6}\cmidrule(lr){7-8}
Training variant & Bbox & Mask & Goal & Traj & Tuto & RDem & HDem & Overall \\
\midrule
CueBridge-WAM w/o RACT ($\beta=0$)
 & 48.4 & \textbf{59.4} & 65.6 & 64.1 & 54.7 & 53.8 & 63.8 & 58.5 \\
No virtual step ($\eta_{\rm in}=0$)
 & 57.8 & \textbf{59.4} & 59.4 & 60.9 & 57.8 & 57.5 & 61.3 & 59.2 \\
Unanchored step ($\kappa=0$)
 & 59.4 & 54.7 & 59.4 & 60.9 & 59.4 & 56.3 & \textbf{68.8} & 60.0 \\
CueBridge-WAM (full RACT)
 & \textbf{65.6} & \textbf{59.4} & \textbf{68.8} & \textbf{68.8}
 & \textbf{64.1} & \textbf{61.3} & \textbf{68.8} & \textbf{65.2} \\
\bottomrule
\end{tabular*}
\end{table*}

Table~\ref{supp:tab:controls} shows that retaining the query action loss without a virtual update raises overall success from $58.5\%$ to $59.2\%$. Taking an unanchored source step brings a further increase to $60.0\%$. 
With masked-response anchoring, overall success increases from $60.0\%$ to $65.2\%$. The gain spans all six robot-derived context types, while
human-demonstration success remains unchanged at $68.8\%$.


\section{Context Construction Cost: A RoboTwin Case Study}
\label{supp:cost}

We use the eight tasks in our RoboTwin evaluation---five unseen and three seen tasks---as a small case study of the additional cost of constructing task contexts from existing robot data. Across the six robot-derived context types, these tasks comprise 400 evaluation cases: for each task, eight cases for each of the five image-based types and ten for robot demonstrations.

Constructing these contexts with our pipeline used approximately US\$6 in Qwen3.8-Max charges and 0.26\% of one week's GPT-6.1 Sol allowance under an existing ChatGPT Pro~200 subscription. Subscription usage is reported separately because it has no direct per-call price.
For a rough comparison, generating one human demonstration for each of these 400 cases, with each clip matching the duration of its robot rollout, would require approximately 40 minutes of video. 
At Tencent Cloud's listed rate of US\$0.144 per output second for silent 720p generation with Kling~3.0 Omni and a reference video,\footnote{Tencent Cloud MPS, ``Pay-As-You-Go,'' AI Video Generation pricing: \url{https://www.tencentcloud.com/document/product/1041/49204}.} the estimated fee for approximately 40 minutes of output is US\$346, assuming one accepted clip per case and excluding preprocessing, regeneration, and review. 
This is an illustrative estimate, not the cost of the HumanGen inputs used in our HDem evaluation.

Under the one-demonstration-per-case comparison above, manual collection would require 400 task-matched human recordings across the eight RoboTwin tasks. We instead constructed six types of task context from existing robot observations, actions, and metadata. The same pipeline can be applied to additional suitable robot episodes without the cost of recording or generating a new human demonstration for each one.

\section{Real-Robot Results by Context Type}
\label{supp:realoutcomes}
Table~\ref{supp:tab:realcells} breaks down the Cobot Magic results by context type, complementing the aggregate results in Table~4 of the main paper. We report SR and GPIR using the same definitions as in the main paper.

\begin{table*}[t]
\centering
\caption{\textbf{Cobot Magic results (\%) by context type.}
Each context column uses 18 rollouts for SR and nine task pairs for GPIR;
Overall pools 126 rollouts and 63 pairs for each \method{} variant.
The text-conditioned OpenWAM-Alpha baseline is reported only under
Overall SR. Dashes denote unreported entries. Bold marks the best
reported result in each column within each metric.}
\label{supp:tab:realcells}
\small
\setlength{\tabcolsep}{3pt}
\begin{tabular*}{\textwidth}{@{\extracolsep{\fill}}l*{8}{c}@{}}
\toprule
Model & Bbox & Mask & Goal & Traj & Tuto & RDem & HDem & Overall \\
\midrule
\multicolumn{9}{@{}l}{\textit{Success rate (SR) $\uparrow$}} \\
\addlinespace[2pt]
OpenWAM-Alpha
 & --- & --- & --- & --- & --- & --- & --- & 31.7 \\
\method{} w/o anchoring
 & \textbf{33.3} & 44.4 & \textbf{27.8} & 50.0 & \textbf{44.4} & \textbf{50.0} & 38.9 & 41.3 \\
\method{}
 & \textbf{33.3} & \textbf{50.0} & \textbf{27.8} & \textbf{61.1} & \textbf{44.4} & 44.4 & \textbf{50.0} & \textbf{44.4} \\
\midrule
\multicolumn{9}{@{}l}{\textit{Goal-pair inconsistency rate (GPIR) $\downarrow$}} \\
\addlinespace[2pt]

\method{} w/o anchoring
 & 44.4 & 44.4 & \textbf{11.1} & \textbf{33.3} & \textbf{44.4} & 55.6 & 55.6 & 41.3 \\
\method{}
 & \textbf{22.2} & \textbf{33.3} & 33.3 & 55.6 & \textbf{44.4} & \textbf{44.4} & \textbf{11.1} & \textbf{34.9} \\
\bottomrule
\end{tabular*}
\end{table*}

Across the seven context types, masked-response anchoring raises overall SR from 41.3\% to 44.4\% and lowers GPIR from 41.3\% to 34.9\%. Human demonstrations and trajectory sketches show
the largest SR gains: from 38.9\% to 50.0\% for HDem and from 50.0\% to 61.1\% for Traj. 

\section{Limitations and Future Work}
\label{supp:limitations}

\noindent\textbf{Viewpoint of task contexts.}
The images and videos used to specify tasks are predominantly first-person views, both for image-based contexts and for robot and human demonstrations. We have not systematically evaluated third-person task contexts. 

\noindent\textbf{Temporal sampling.}
We sample demonstration videos at a fixed stride of 20 source frames, regardless of how quickly the demonstrator moves. During slow movements or pauses, the model may encode several nearly identical frames. We have not evaluated other strides. Comparing rollout success and encoding time across strides would show whether fewer frames suffice or whether a coarser stride misses brief but important actions.

\noindent\textbf{Transfer across model architectures.}
We have evaluated our multi-context training approach only with OpenWAM-Alpha as the backbone. 
The next step is to verify whether our methodology remains effective and our conclusions hold true under other model architectures.

\section{Real-Robot Rollouts Across Context Types}
\label{supp:demos}

\begin{figure*}[t]
\centering
\includegraphics[width=\textwidth]{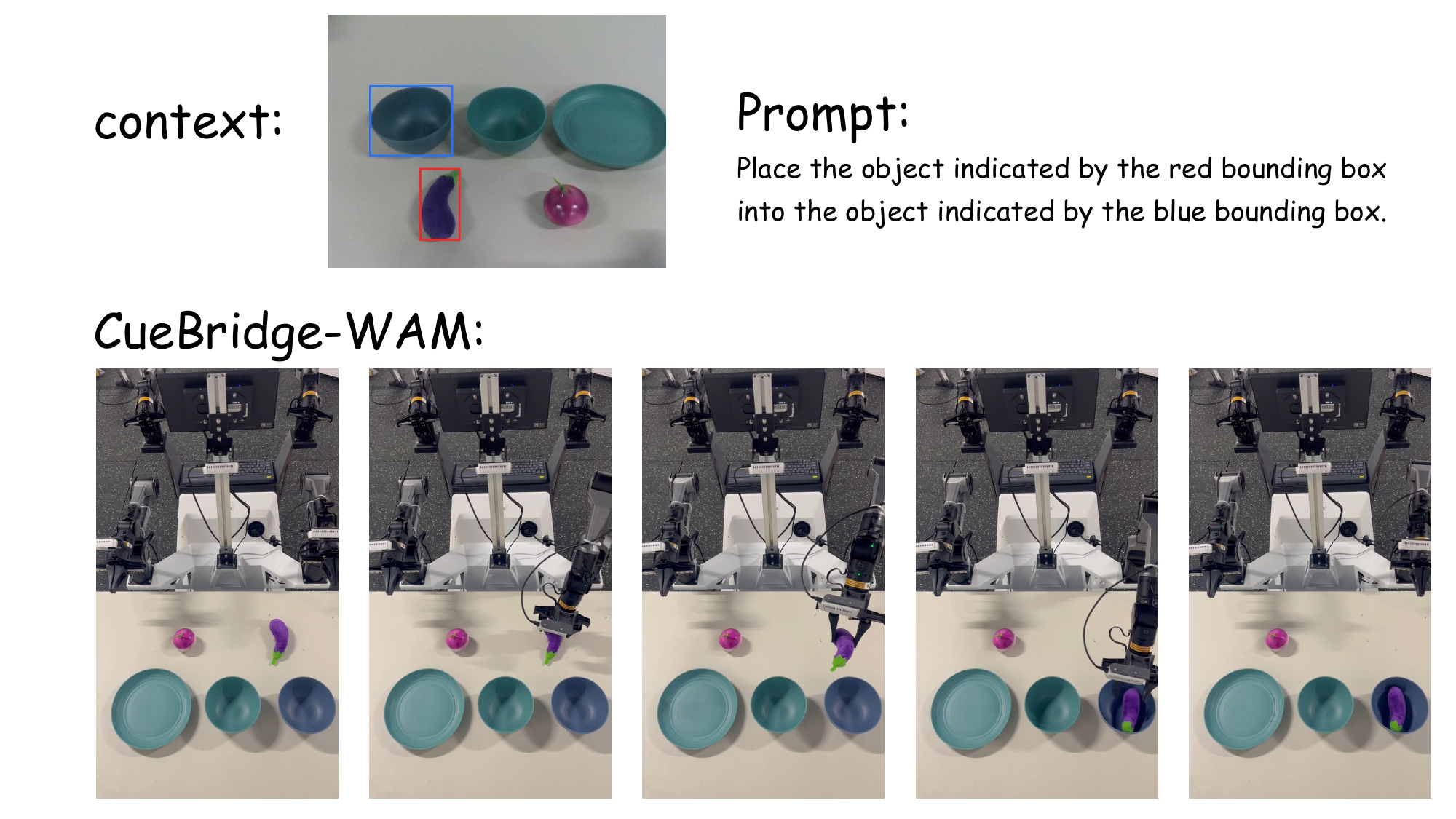}
\caption{Real-robot rollout with bounding-box context.}
\label{supp:fig:bbox}
\end{figure*}

\begin{figure*}[t]
\centering
\includegraphics[width=\textwidth]{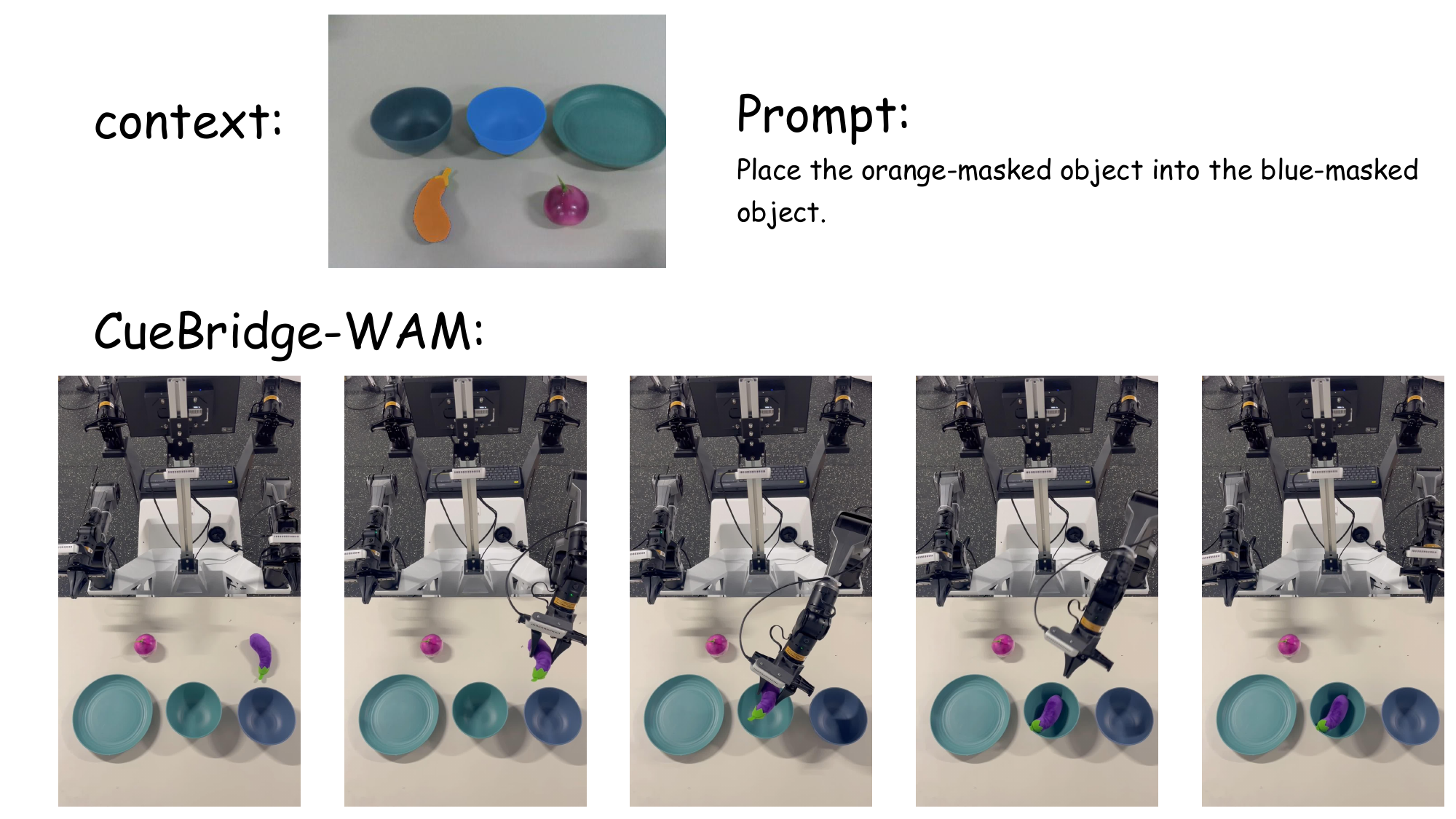}
\caption{Real-robot rollout with segmentation-mask context.}
\label{supp:fig:mask}
\end{figure*}

\begin{figure*}[t]
\centering
\includegraphics[width=\textwidth]{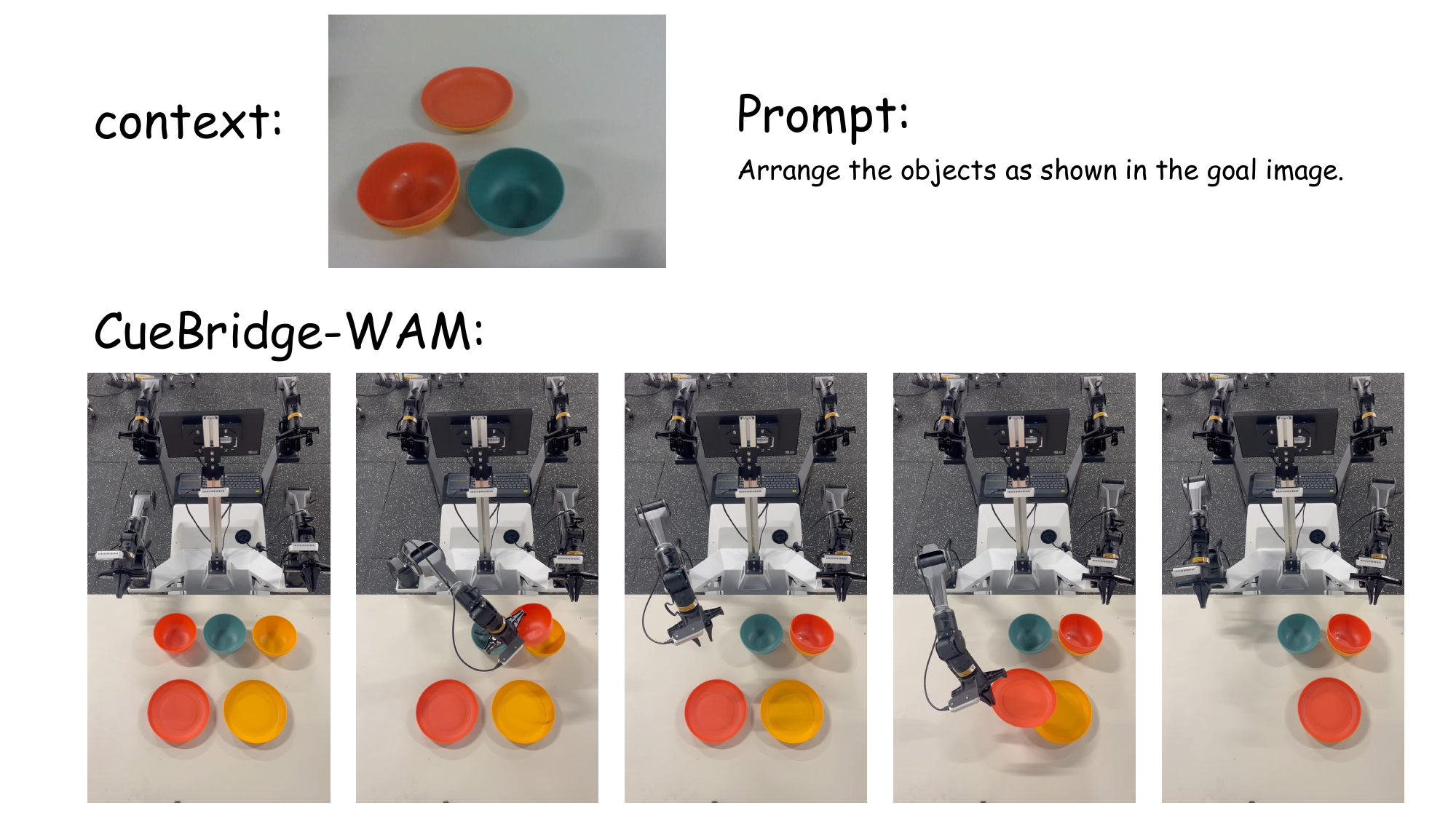}
\caption{Real-robot rollout with goal-image context.}
\label{supp:fig:goal}
\end{figure*}

\begin{figure*}[t]
\centering
\includegraphics[width=\textwidth]{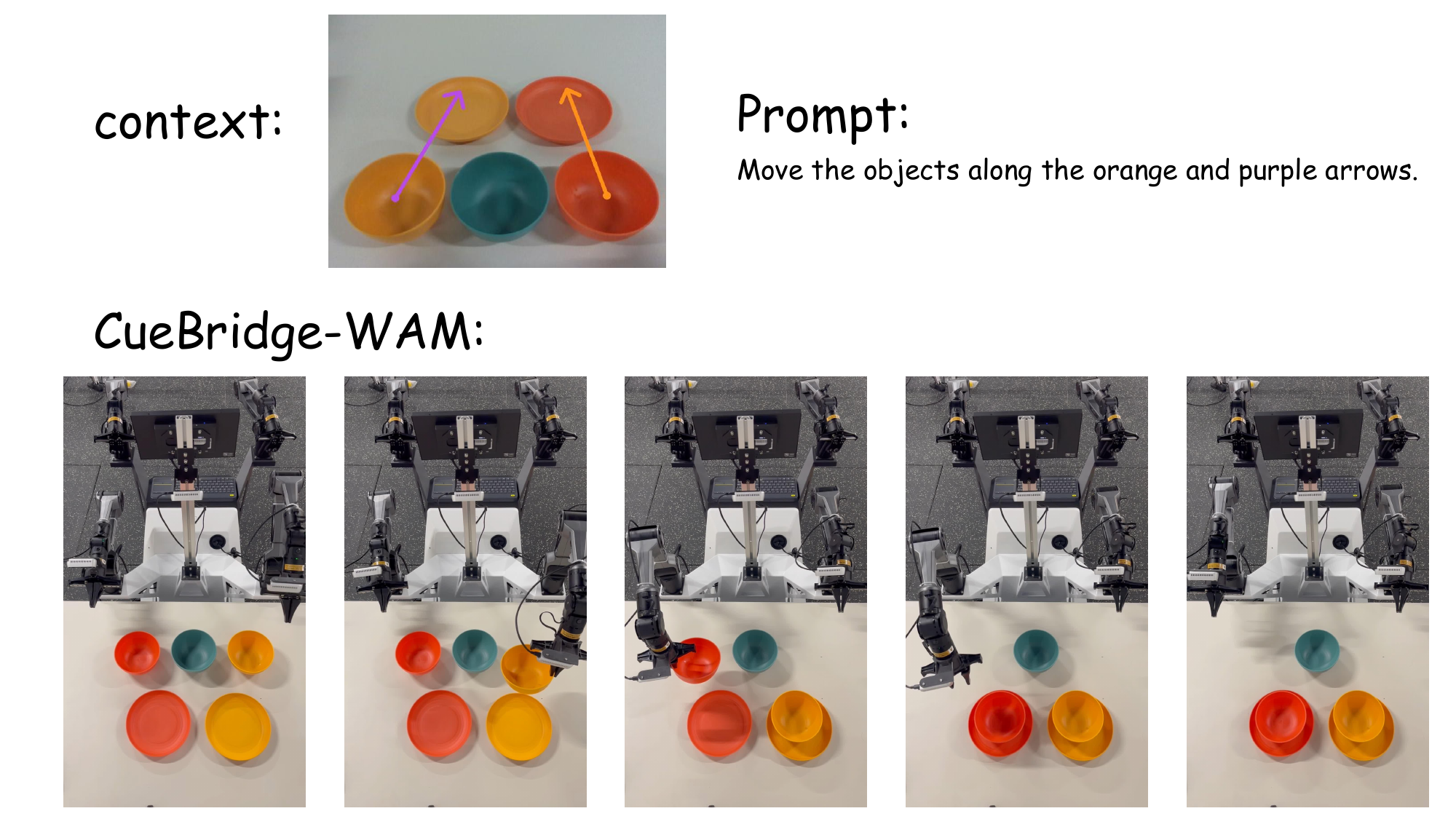}
\caption{Real-robot rollout with trajectory-sketch context.}
\label{supp:fig:traj}
\end{figure*}

\begin{figure*}[t]
\centering
\includegraphics[width=\textwidth]{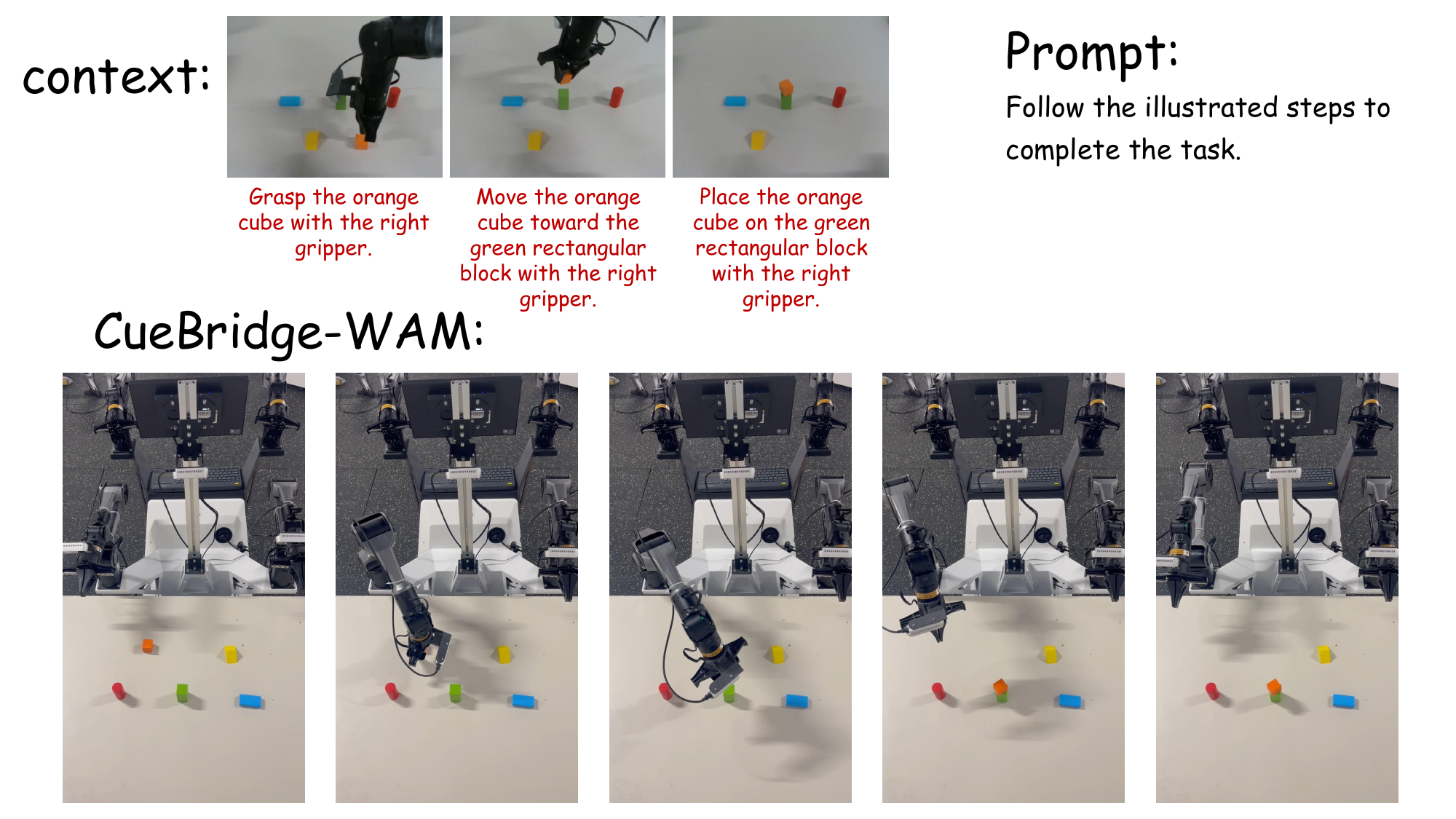}
\caption{Real-robot rollout with interleaved image-text tutorial context.}
\label{supp:fig:tuto}
\end{figure*}

\begin{figure*}[t]
\centering
\includegraphics[width=\textwidth]{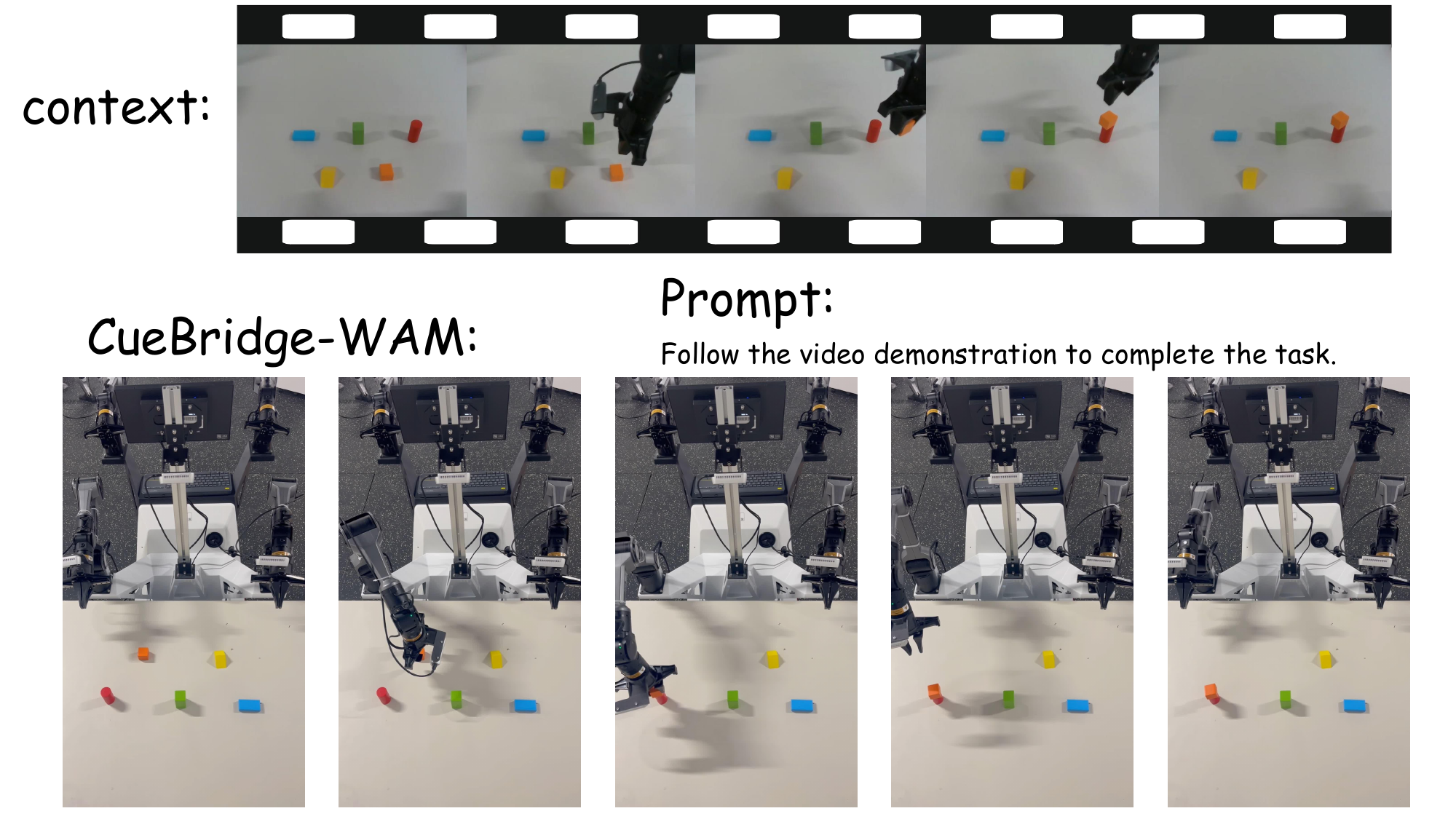}
\caption{Real-robot rollout with robot-demonstration context.}
\label{supp:fig:rdem}
\end{figure*}

\begin{figure*}[t]
\centering
\includegraphics[width=\textwidth]{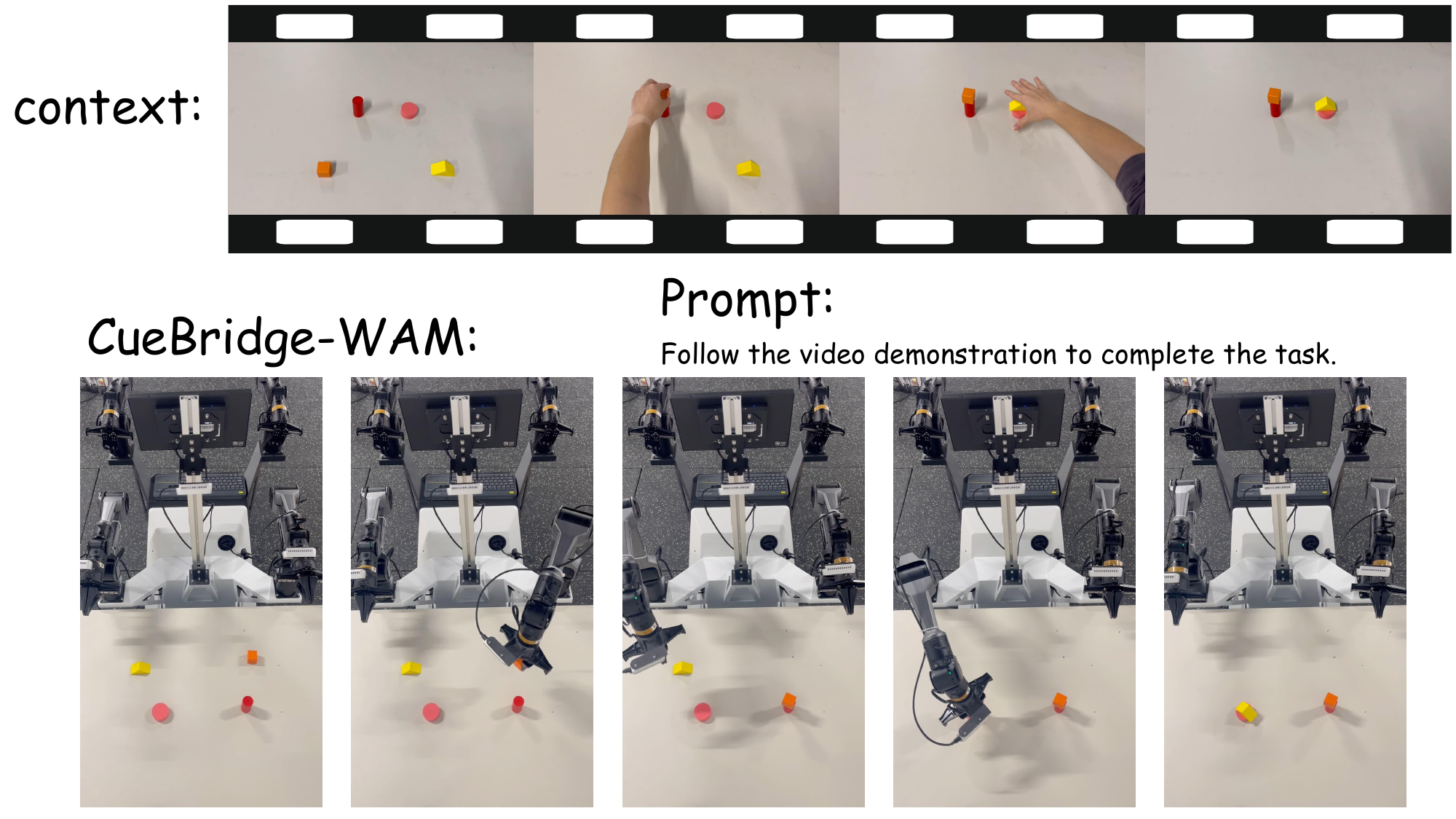}
\caption{Real-robot rollout with human-demonstration context.}
\label{supp:fig:hdem}
\end{figure*}

Figures~\ref{supp:fig:bbox}--\ref{supp:fig:hdem} present seven real-robot rollouts, one for each context type. 

\end{document}